\documentclass[11pt,a4paper]{article}

\usepackage[T1]{fontenc}
\usepackage{lmodern}
\usepackage[a4paper,textwidth=144mm,textheight=240mm,vmarginratio=1:1]{geometry}
\usepackage{amsmath}
\usepackage{amssymb}
\usepackage{graphicx}
\usepackage{booktabs}
\usepackage[numbers,sort&compress]{natbib}
\usepackage{hyperref}

\graphicspath{{figures/}}

\title{Does deterministic inversion of diffusion models reproduce human brightness illusions?}
\author{Naoyuki Awano\\Kokushikan University, Japan}
\date{}

\begin{document}

\maketitle

\begin{abstract}
\emergencystretch=1em
Many brightness illusions have been explained by difference-of-Gaussians (DoG) models, which predict their direction, size dependence and spatial form. Diffusion models have been reported to change images in the direction of these illusions during deterministic inversion. Stimuli of six illusions were inverted with ten diffusion models (diffusion and flow-matching formulations, in latent and pixel space), and decoded luminance changes were evaluated against five criteria: human direction, magnitude above chance, sign invariance under stimulus shifts, and agreement with DoG models in size dependence and form. At equal image and noise coefficients, the models in the human direction varied by illusion and could not be grouped by formulation or space. Most combinations in that direction failed at least one other criterion; treating agreement in direction as a reproduction of the illusions is therefore not supported by these measurements. Three of 60 met all five criteria: the Chevreul illusion in DeepFloyd IF Stage I and the ablated diffusion model (ADM), and Mach bands in ADM. Both models, trained without perceptual data, produced DoG-like changes confined to luminance edges.

\end{abstract}

\section{Introduction}
\label{sec:1}

Regions with the same physical luminance can appear to differ in brightness depending on the arrangement of their surroundings. This phenomenon is called a brightness illusion. One group of brightness illusions has been explained by a model of receptive fields whose centre and surround have opposite signs (difference of Gaussians, DoG). Mach bands, the Chevreul illusion and the Hermann grid illusion, which arise near luminance edges, have long been treated as examples of lateral inhibition modelled by a single-scale DoG~\citep{ratliff1965mach,spillmann1994hermann}. In simultaneous brightness contrast (SBC), grating induction (GI) and White's illusion, the brightness of regions away from the edges changes with the arrangement of the surroundings, and a single-scale DoG cannot account for these three together with the first three. SBC and GI have been explained by a sum of DoGs at multiple scales~\citep{blakeslee1997similar}, and a multiscale model that adds orientation to this sum (oriented difference of Gaussians, ODOG) made it possible to account for all three, including White's illusion, with a single model~\citep{blakeslee1999multiscale}. The DoG account determines more than the sign of the change in brightness. How the response changes with the primary variable of the stimulus, such as the step width, the patch size or the grating period, and what spatial form the response takes around the features of the stimulus (such as edges, the ends of a luminance ramp and the intersections of a grid) also follow from the form of the filters. Therefore, to say that a system reproduces a brightness illusion, it is necessary, in addition to the sign agreeing with the human direction, to examine whether the dependence on the primary variable and the form of the response agree with the DoG account.

Neural networks have been reported to show illusions in the same direction as humans: brightness and colour illusions in convolutional networks~\citep{gomezvilla2020color} and motion illusions in a video-prediction network~\citep{watanabe2018illusory}. A diffusion model is also a generative model built from neural networks: it defines a process that adds noise to an image little by little until the image becomes pure noise, and it is trained to generate images by reversing this process. Deterministic inversion runs the generation steps backwards, mapping a given image towards noise along a deterministic trajectory~\citep{song2021denoising}, and each intermediate state can be converted back into an image. Models that run this process on a compressed representation of the image (latent-space models) convert the state with a decoder, and models that run it on the pixels (pixel-space models) only rescale the values. \citet{gomezvilla2025art} examined visual illusions in diffusion models in two ways: by inverting existing illusion stimuli with denoising diffusion implicit models (DDIM), and by generating new illusion images with text-to-image models and verifying them in a psychophysical experiment with human observers. In the inversion part, they showed that regions with the same physical luminance change in the same direction as the human illusion. Quantitatively, they reported the percentage of images that passed a threshold test for the brightness-illusion image dataset BRI3L~\citep{roy2024bri3l} and for several colour-illusion datasets; qualitatively, they displayed inversion outputs for illusion images including the Chevreul illusion. The result of the inversion part is an important finding: models trained without perceptual data show responses in the same direction as human early vision. However, what their quantitative test verifies needs to be examined against the requirements for reproduction stated above.

For each annotated target region, this test compares the luminance change from the input with a threshold. It therefore cannot establish whether the change is specific to the location of the illusion. Because the test includes neither the difference in change between regions of the same physical luminance nor a comparison with regions other than the targets, a luminance change common to the whole image, or chance fluctuation that arises anywhere in the stimulus, is not distinguished from a change in the direction of the illusion. In addition, two further points cannot be established from the percentage that aggregates the test outcomes. The first is whether the dependence on the primary variable and the spatial form of the response, described above, agree with the DoG account. The percentage is a single value pooled over stimuli that differ in the primary variable, and it does not contain the spatial distribution of the response. The second is whether the test outcome is independent of the position of the stimulus. Some diffusion models have processing units at fixed positions on the image (such as latent-space cells or image patches), and if the response changes with the position of the stimulus relative to these processing units, a value measured at a single position includes a component that depends on this relative position. The present study therefore evaluates the changes in the decoded images against five criteria: human direction, magnitude above chance fluctuation, sign invariance under shifts of the stimulus, and agreement with the DoG account in the dependence on the primary variable and in spatial form. A change that does not meet these criteria cannot be regarded as a reproduction of the illusion, even if its direction agrees with the human direction.

The question of the present study is as follows: to what extent, and under which conditions, do the outputs of deterministic inversion reproduce human brightness illusions? To answer this question, stimuli of the six brightness illusions listed above are inverted deterministically with ten publicly available diffusion models, and the luminance changes in the decoded images are evaluated against the criteria of the preceding paragraph. The stimuli are generated at several levels of the primary variable of each illusion (the step width, the patch size, the grating period and so on) and of contrast, and a shift series, in which the stimuli are shifted by whole pixels, is added to them. To compare the dependence on the primary variable and the form of the response with the DoG account, DoG-family models ranging from single-scale DoGs to published multiscale models are applied to the same stimuli and evaluated with the same metrics. In addition, where human measurements of the magnitude or the spatial distribution of an illusion can be matched to the present stimuli, the changes in the outputs of the models are compared with those measurements. Whether the changes amount to a reproduction of the illusion is examined from the evaluation against the criteria together with this comparison.

\section{Methods}
\label{sec:2}

Stimuli of six brightness illusions were inverted deterministically with ten diffusion models (six latent-space models and two pixel-space models at $512 \times 512$~px, hereafter 512~px, and two pixel-space models at $64 \times 64$~px, hereafter 64~px; \S\ref{sec:2.2}). The luminance changes in the decoded images of the intermediate states were compared with the human illusions and with DoG-family baselines (\S\ref{sec:2.6}).

\subsection{Stimuli}
\label{sec:2.1}

\subsubsection{Selection of illusions}
\label{sec:2.1.1}

Six brightness illusions were used: three local edge effects, namely Mach bands, the Chevreul illusion (luminance staircase) and the Hermann grid illusion, and three large-scale context effects, namely simultaneous brightness contrast (SBC), White's illusion and grating induction (GI). The illusions were selected on two grounds. First, an account by DoG-family models has been given in the literature, or the illusion has been used as a main test stimulus for DoG-family models. The three local edge effects are treated as classical examples of lateral inhibition~\citep{ratliff1965mach,spillmann1994hermann}, and the three large-scale context effects are the illusions that Blakeslee and McCourt addressed with multiscale filter models in a series of studies~\citep{blakeslee1997similar,blakeslee1999multiscale,blakeslee2004unified}. Second, the stimulus consists only of an arrangement of greyscale luminance and requires no cue other than luminance (three-dimensional interpretation, transparency or colour). The Cornsweet illusion was excluded because multiscale DoGs cannot account for it~\citep{blakeslee1997similar}. The arrangements of SBC and White's illusion followed SBC-small, SBC-large and White effect in the standard stimulus set of \citet{robinson2007explaining} (RHS2007).

\subsubsection{Generation rules and common conventions}
\label{sec:2.1.2}

The stimuli were generated for the present study as 8-bit greyscale arrays (pixel values 0--255). Existing stimuli were not used, because BRI3L~\citep{roy2024bri3l} does not include Mach bands or the Chevreul illusion and the RHS2007 stimuli in \texttt{stimupy}~\citep{schmittwilken2023stimupy} have fixed arrangements defined in visual angle. The following conventions are common to the six illusions.

\paragraph{Luminance convention.} The dark and light levels were determined by the contrast $c \in \{0.50, 0.75, 1.00\}$ as
\begin{equation}\label{eq:lum-convention}
L_{\mathrm{dark}} = \mathrm{round}\big((1-c)\cdot 128\big), \qquad L_{\mathrm{light}} = 255 - L_{\mathrm{dark}}.
\end{equation}

\paragraph{Units and levels of the primary variable.} The primary variable of each illusion (ramp width, step width, corridor width, patch size, stripe width and period) was specified in pixels, not as a fraction of the image size, and its levels were spaced logarithmically in factors of two (except for the step edge $w = 0$ of Mach bands). The primary variable was specified in pixels because the processing units of the models (8-px cells, 16-px tokens and patches, and convolution kernels; \S\ref{sec:2.2.2}) are fixed in pixels, and this allows the spatial scale at which an effect appears to be compared directly with the processing units. The smallest levels include some below the cell size of the latent-space models (8~px); their treatment in the summaries is defined in \S\ref{sec:2.5.2}. In what follows, the primary variables of the six illusions are referred to collectively as the width (including the patch size of SBC and the period of GI).

\paragraph{Resolution.} Stimuli were generated directly at 512~px and 64~px (not by downsampling), with the fixed elements (\S\ref{sec:2.1.3}) at 64~px set to 1/8 of their 512-px values except for the inner square of the Hermann grid (supplementary material, section G.1). The 64-px stimuli thus represent the same field of view with 1/8 of the pixels along each dimension: a size of $n$~px in the 64-px stimuli corresponds to $8n$~px in the 512-px stimuli, and sizes converted in this way are given in 512-px-equivalent pixels. Comparisons with the DoG-family baselines (\S\ref{sec:2.6}) and with human measurements (\S\ref{sec:2.5.2}) use this eightfold correspondence, whereas the shift series uses the pixels of the 64-px image as they are.

\paragraph{Shifted and mirrored replicates.} Because the inversion is deterministic and always gives the same result for the same image, the variability of the results cannot be estimated by repeating it. Therefore, for each condition (a combination of illusion, level of the primary variable and contrast), four images that differ only in arrangement were generated and treated as four measurements of the same condition. These are three images shifted by $s \in \{0, 3, 5\}$~px (to the right for Mach bands and the Chevreul illusion, which are uniform in the vertical direction, and diagonally towards the lower right for the other four illusions) and one mirrored image at $s = 0$, in which the luminances of the squares and the corridors are exchanged for the Hermann grid and the left and right arrangement is exchanged for the other five illusions. The shifts $s = 3$ and $s = 5$ were chosen to avoid multiples of 8~px, because a shift by a multiple of 8~px gives the same position of the stimulus relative to the cells of the latent-space models as $s = 0$. The mirrored image is included to distinguish a response to the luminance structure from a property of a model that changes particular positions or a particular polarity of the image preferentially. The set of stimuli consisting of these four images for each level of the primary variable and each contrast is called the main set, to distinguish it from the shift series (\S\ref{sec:2.1.4}).

\subsubsection{Structure and primary variable of each illusion}
\label{sec:2.1.3}

\begin{figure}[tbp]
\centering
\includegraphics{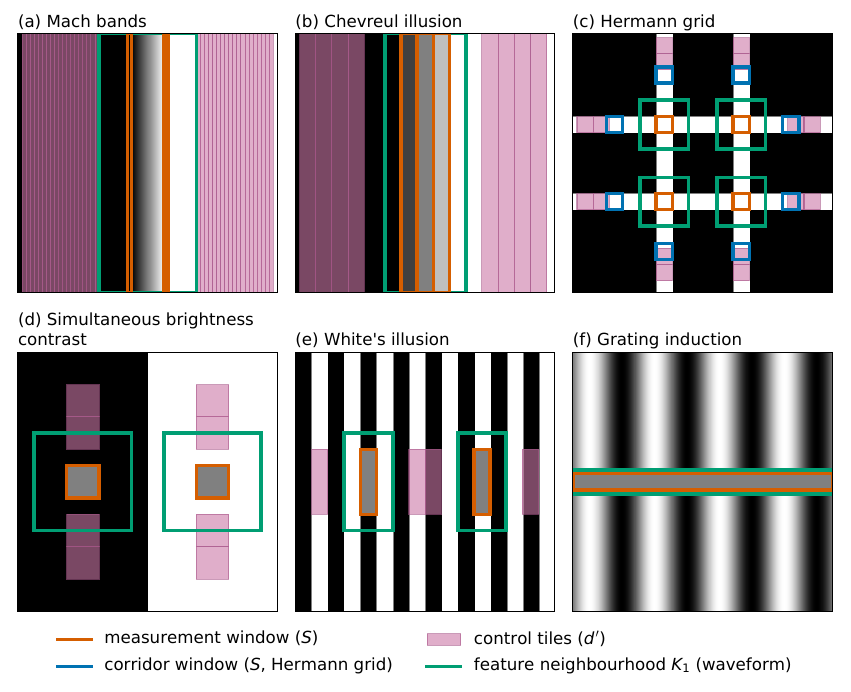}
\caption{Examples of the six illusions (512-px stimuli at wide settings of the primary variable; the same definitions apply at every width) and regions used for the metrics (\S\ref{sec:2.5.2} and \S\ref{sec:2.5.3}): measurement windows for $S$ (vermilion; plus blue corridor windows in (c)), control tiles for $d'$ (semi-transparent reddish-purple; absent in (f), which uses projections onto neighbouring frequencies) and feature neighbourhoods $K_1$ for waveform correlation (green). Extent of $K_1$: (a) the ramp and 64~px beyond each knee; (b) the three inner steps and one step width beyond; (c) a square of side three corridor widths around each intersection; (d, e) each patch and a margin of one patch size or patch width around it; (f) the test field and 8 rows above and below. Pixel constants of all regions are divided by 8 for the 64-px stimuli (except the GI edge-row exclusion for $S$; \S\ref{sec:2.5.2}).}
\label{fig:M-1}
\end{figure}

Examples of the stimuli of the six illusions are shown in figure~\ref{fig:M-1}, the levels of the primary variable and the numbers of stimuli are given in table~\ref{tab:M-1}, and further details of the construction of the stimuli are given in supplementary material, section G.1.

\begin{table}[tbp]
\caption{Parameter levels and image counts for the six illusions (Mach, Mach bands; Chev, Chevreul illusion; Herm, Hermann grid; SBC, simultaneous brightness contrast; White, White's illusion; GI, grating induction). Main set: three contrasts ($c \in \{0.50, 0.75, 1.00\}$) $\times$ four replicates ($s \in \{0, 3, 5\}$~px and one mirrored image) per level (\S\ref{sec:2.1.2}). Shift series: shifts of 0--15~px (512~px) or 0--7~px (64~px) at $c = 1.00$, non-mirrored (\S\ref{sec:2.1.4}).}
\label{tab:M-1}
\centering
\footnotesize
\setlength{\tabcolsep}{3pt}
\begin{tabular}{llllr@{\hspace{12pt}}lr}
\toprule
 & & & \multicolumn{2}{c}{Main set} & \multicolumn{2}{c}{Shift series} \\
\cmidrule(lr){4-5}\cmidrule(l){6-7}
Illusion & Primary variable & Resolution & Levels (px) & Images & Levels (px) & Images \\
\midrule
Mach  & ramp width $w$     & 512~px & 0, 1, 2, 4, 8, 16, 32, 64, 128 & 108 & 4, 16, 64      & 48 \\
      &                    & 64~px  & 0, 1, 2, 4, 8, 16              & 72  & 4, 16          & 16 \\
\addlinespace
Chev  & step width $w$     & 512~px & 4, 8, 16, 32, 64               & 60  & 16, 32, 64     & 48 \\
      &                    & 64~px  & 2, 4, 8                        & 36  & 4, 8           & 16 \\
\addlinespace
Herm  & corridor width $w$ & 512~px & 4, 8, 16, 32, 64               & 60  & 8, 16, 32      & 48 \\
      &                    & 64~px  & 2, 4, 8                        & 36  & 2, 4           & 16 \\
\addlinespace
SBC   & patch size $a$     & 512~px & 4, 8, 16, 32, 64, 128          & 72  & 8, 16, 32      & 48 \\
      &                    & 64~px  & 2, 4, 8, 16                    & 48  & 2, 4           & 16 \\
\addlinespace
White & stripe width $w$   & 512~px & 4, 8, 16, 32, 64               & 60  & 8, 16, 32      & 48 \\
      &                    & 64~px  & 2, 4, 8                        & 36  & 2, 4           & 16 \\
\addlinespace
GI    & period $P$         & 512~px & 16, 32, 64, 128, 256, 512      & 72  & 16, 64, 256    & 48 \\
      &                    & 64~px  & 8, 16, 32, 64                  & 48  & 8, 32          & 16 \\
\bottomrule
\end{tabular}

\par\medskip
\begin{minipage}{\textwidth}
\footnotesize
Note. The public data also include an 8-px period (16 images) in the 512-px grating-induction shift series, which is not reported in the present study.
\end{minipage}
\end{table}

\paragraph{Mach bands.} From left to right, the stimulus consists of a uniform dark plateau, a linear ramp and a uniform light plateau; the two ends of the ramp are called the knees. The primary variable is the ramp width $w$ (table~\ref{tab:M-1}; $w = 0$ is a step edge). Human observers see a dark band just outside the knee on the dark side and a bright band just outside the knee on the light side~\citep{ratliff1965mach}, but no bands at a step edge~\citep{ross1989conditions,ratliff1984why}; the step edge and the narrowest ramps are excluded from the summaries (\S\ref{sec:2.5.2}).

\paragraph{Chevreul illusion.} Five uniform vertical steps form a staircase; the three inner steps have the same width $w$ (table~\ref{tab:M-1}), the central step has the value 128 and lies at the image centre, and the two outer steps provide the inner steps with darker and lighter neighbours. Within each step, human observers see a brightness gradient across the whole step, darker near the lighter neighbour and brighter near the darker neighbour~\citep{chevreul1839loi,ratliff1965mach,kusaka1982suppression,peromaa2004separation}.

\paragraph{Hermann grid.} Two vertical and two horizontal light corridors run from edge to edge of the image on a dark background and form four intersections. The primary variable is the corridor width $w$ (table~\ref{tab:M-1}), and the side of the inner square enclosed by the corridors is fixed (120~px at 512~px). With dark squares, human observers see dark spots at the intersections, and with light squares they see bright spots~\citep{hermann1870erscheinung,spillmann1994hermann}; that is, the brightness of the intersections appears shifted, relative to the corridors, towards the luminance of the squares.

\paragraph{Simultaneous brightness contrast (SBC).} The image is divided into a uniform dark and a uniform light inducing half-field (256~px wide each), and a grey (128) square patch of size $a$ (table~\ref{tab:M-1}) is placed at the centre of each half-field, so that the distance from the centre of the patch to the half-field boundary (128~px) does not depend on $a$. This arrangement corresponds to the SBC stimulus of \citet{blakeslee1999multiscale}. Human observers see the patch on the dark half-field as brighter and the patch on the light half-field as darker~\citep{heinemann1955simultaneous}.

\paragraph{White's illusion.} Vertical stripes of width $w$ (table~\ref{tab:M-1}), alternately dark and light, fill the image, and two grey (128) patches of width $w$ and height 128~px are placed on two stripes of opposite polarity. Human observers see the patch on a dark stripe (with light stripes on both sides) as brighter and the patch on a light stripe as darker~\citep{white1979new,blakeslee2004unified}.

\paragraph{Grating induction (GI).} Vertical sinusoidal gratings with the same phase are placed in the upper and lower inducing fields, and a uniform test field (128) of height $H_t = 32$~px lies between them. The inducing grating is
\begin{equation}\label{eq:gi-grating}
L(x) = \bar{L} + \eta \cdot A \cdot \sin\big(2\pi (x - s)/P\big), \qquad \bar{L} = \frac{L_{\mathrm{dark}} + L_{\mathrm{light}}}{2}, \quad A = \frac{L_{\mathrm{light}} - L_{\mathrm{dark}}}{2},
\end{equation}
where $\eta = \pm 1$ is the sign of the grating ($+1$ for non-mirrored images and $-1$ for the mirrored replicate), $P$ is the period (the primary variable; table~\ref{tab:M-1}) and $s$ is the shift. Human observers see in the test field a grating with the same period as the inducing grating, in counterphase~\citep{mccourt1982spatial,foley1985visual}.

\subsubsection{Shift series}
\label{sec:2.1.4}

Separately from the main set, shift series were generated to examine whether the response depends on the position of the stimulus. For some levels of the primary variable (table~\ref{tab:M-1}), the shift was varied in 1-px increments, in the same directions as for the replicates, from 0 to 15~px for the 512-px stimuli and from 0 to 7~px for the 64-px stimuli, at $c = 1.00$ with the non-mirrored arrangement. The range for the 512-px stimuli covers the 16~px of the largest processing unit, and that for the 64-px stimuli covers 8~px, the largest downsampling factor of the U-Nets (\S\ref{sec:2.2.2}). A change that varies with the shift depends on the position of the stimulus relative to a structure fixed on the image, such as the processing units of the model (\S\ref{sec:2.7}).

\subsection{Models}
\label{sec:2.2}

The intermediate states obtained by deterministic inversion form a sequence in which the image component shrinks and the noise component grows, and the method of the present study is to convert each intermediate state to an image and examine it (\S\ref{sec:2.3}). The models in the present study fall into two groups by the formulation of how noise is added: those trained with a variance-preserving diffusion process, which can be inverted deterministically with DDIM~\citep{song2021denoising} (DDIM models), and those trained with flow matching~\citep{lipman2023flow,liu2023flow}, which can be inverted deterministically by integrating the learned velocity field (flow-matching models). How the noise levels of the intermediate states are matched between the two formulations is described in \S\ref{sec:2.4}.

\subsubsection{Selection of models}
\label{sec:2.2.1}

Ten publicly available diffusion models were used. The models were selected on two grounds: (i) the trained weights are public and can be used for research, and (ii) the formulation (DDIM or flow matching) allows deterministic inversion to be implemented. Within this range, the models were chosen to include both formulations (DDIM models and flow-matching models) and both spaces in which the models operate (latent space and pixel space). These differences are confounded with the training data, the model size and the type of conditioning, so formulation and space were not tested as factors, and the results are described for each model and illusion. To make the models comparable, the input resolution was 512~px for all models except DeepFloyd IF Stage I and ADM, which were trained on 64-px images and were run at 64~px.

\subsubsection{Three groups of models}
\label{sec:2.2.2}

\paragraph{Latent-space models (six).} SD 1.5, SD 2.1 and SDXL (SD, Stable Diffusion) are DDIM models, and SD3 Medium, SD3.5 Medium and FLUX.1 [dev] are flow-matching models~\citep{rombach2022highresolution,podell2024sdxl,esser2024scaling,blackforestlabs2024flux}. All of them run the diffusion process on a latent representation obtained by compressing the image with a variational autoencoder (VAE), and decoding returns the representation to the original number of pixels. Because the intermediate states are decoded with the VAE (\S\ref{sec:2.3.1}), the outputs of these models include both changes due to the diffusion process and changes due to the encoding and decoding by the VAE. Each point of the latent representation corresponds to an $8 \times 8$~px region of the image (a cell), and the cell is the processing unit. SD3 Medium, SD3.5 Medium and FLUX.1 [dev] combine $2 \times 2$ points of the latent representation ($16 \times 16$~px of the image) into one token processed by a Transformer, so the 16-px token is also a processing unit for these models.

\paragraph{512-px pixel-space models (two).} PixelDiT~\citep{yu2026pixeldit} has no VAE; it is a Transformer that divides the image into $16 \times 16$~px patches and applies flow matching directly to the pixels. The class-conditional model trained on ImageNet~\citep{deng2009imagenet} (PixelDiT-C, trained at 512~px) and the text-conditional model (PixelDiT-T) were used. The processing unit is the 16-px patch.

\paragraph{64-px pixel-space models (two).} DeepFloyd IF~\citep{deepfloyd2023if,saharia2022photorealistic} is the model that \citet{gomezvilla2025art} used for their examples of illusion images including the Chevreul illusion. Only its first stage (Stage I) was used; the later stages that upsample the image (Stages II and III) were not used. Stage I is a DDIM model with a convolutional U-Net that operates directly on 64-px images. The ablated diffusion model (ADM; ImageNet 64)~\citep{dhariwal2021diffusion} is the same as DeepFloyd IF Stage I in that it operates in pixel space, uses a U-Net, the same noise schedule and the same prediction target (the noise), and runs at 64~px; it differs in the type of conditioning (class label versus text), the training data (ImageNet versus LAION~\citep{schuhmann2022laion5b}) and the model size (295.9 million versus 4.3 billion parameters). ADM was added to distinguish whether the responses observed in DeepFloyd IF Stage I are specific to this model or common to pixel-space models operating at 64~px. The processing unit is the convolution kernel; both U-Nets also downsample the image by factors of 2, 4 and 8.

\subsubsection{Conditioning}
\label{sec:2.2.3}

Conditioning is an additional input given to a model to specify the content of generation (a text or an object class label). Because the present study examines the response to the stimulus itself, the inversion was performed with this input effectively disabled. The text-conditional models (the SD models, FLUX.1 [dev], DeepFloyd IF Stage I and PixelDiT-T) were given an empty prompt, and classifier-free guidance~\citep{ho2022classifierfree} was not used. PixelDiT-C was given the null-class input that was included in its training. ADM has no such input, so the noise prediction was computed for each of the 1000 classes and the average was used.

The sources of the weights, the conditioning, the numerical precision, the processing unit and the operating resolution of each model are given in supplementary material, table S1.

\subsection{Inversion procedure}
\label{sec:2.3}

\subsubsection{Common framework}
\label{sec:2.3.1}

Each stimulus $x_0$ was inverted in $N = 50$ steps using Hugging Face \texttt{diffusers}~\citep{vonplaten2022diffusers} or, for PixelDiT and ADM, their public implementations; the checkpoints are listed in supplementary material, table S1. At each step $k$ ($k = 0, \dots, N$), the state was converted to an image (the decoded image), by VAE decoding for the latent-space models and by linear rescaling from the model's input range to pixel values for the pixel-space models. Its luminance $L_k$ was the equally weighted mean of R, G and B (the stimuli are achromatic), in pixel values normalised to 0--1, treated as proportional to luminance (without sRGB nonlinearity) and not clipped. Before the first step, $L_0$ is $x_0$ for the pixel-space models and, for the latent-space models, the image after VAE encoding and decoding, using the mean of the encoder distribution so that $L_0$ does not depend on random sampling.

\subsubsection{DDIM models}
\label{sec:2.3.2}

The DDIM models (SD 1.5, SD 2.1, SDXL, DeepFloyd IF Stage I and ADM) are trained to predict the noise $\epsilon$ from $z_t = \sqrt{\bar{\alpha}_t}\, z_0 + \sqrt{1 - \bar{\alpha}_t}\, \epsilon$ under a noise schedule $\bar{\alpha}_t \in (0, 1]$ ($t \in \{0, \dots, 999\}$; for the v-prediction model SD 2.1, the prediction was converted to $\epsilon$). Deterministic inversion applies the DDIM update~\citep{song2021denoising} along the timesteps of generation in ascending order, $t_1 < \dots < t_N$ (with $t_0 = 0$):
\begin{equation}\label{eq:ddim-inversion}
\hat{z}_0 = \frac{z_{t_k} - \sqrt{1 - \bar{\alpha}_{t_k}} \, \epsilon_\theta(z_{t_k}, t_k)}{\sqrt{\bar{\alpha}_{t_k}}}, \qquad z_{t_{k+1}} = \sqrt{\bar{\alpha}_{t_{k+1}}} \, \hat{z}_0 + \sqrt{1 - \bar{\alpha}_{t_{k+1}}} \, \epsilon_\theta(z_{t_k}, t_k)
\end{equation}
for $k = 0, \dots, N-1$, where $\epsilon_\theta$ is the noise prediction of the model, $z$ is the latent representation (latent-space models) or the pixel values (pixel-space models), and the intermediate state at step $k$ is $z_{t_k}$. The timesteps were taken from the standard generation schedule of each model (DeepFloyd IF Stage I and ADM share the cosine schedule~\citep{nichol2021improved}); the handling of the first step is noted under supplementary material, table S2.

\subsubsection{Flow-matching models}
\label{sec:2.3.3}

The flow-matching models (SD3 Medium, SD3.5 Medium, FLUX.1 [dev] and PixelDiT) are trained to predict, for a state $z_\sigma = (1 - \sigma)\, z_0 + \sigma\, \epsilon$ with noise level $\sigma \in [0, 1]$, the velocity $v_\theta$ from $z_0$ towards the noise~\citep{lipman2023flow,liu2023flow,esser2024scaling}. Deterministic inversion integrates this velocity field with the Euler method along the noise levels of the generation schedule of each model (its default scheduler settings) in ascending order, $0 = \sigma_0 < \sigma_1 < \dots < \sigma_N$:
\begin{equation}\label{eq:fm-inversion}
z_{\sigma_{k+1}} = z_{\sigma_k} + (\sigma_{k+1} - \sigma_k) \, v_\theta(z_{\sigma_k}, \sigma_{k+1})
\end{equation}
for $k = 0, \dots, N-1$, with the velocity evaluated at the noise level at the end of the step; the intermediate state at step $k$ is $z_{\sigma_k}$.

\subsubsection{Scope of interpretation}
\label{sec:2.3.4}

Deterministic inversion follows the generation process in reverse in theory, but in practice it is not exactly reversible. This is because the update at each step contains an approximation: it uses the prediction of the model computed from the state at the start of the step rather than at its end~\citep{mokady2023nulltext}. The present study therefore uses only the trajectory obtained by the inversion (images are not regenerated from the noise) and interprets an intermediate state not as the state at the corresponding point of the generation process but as a state on a trajectory that starts from the stimulus and proceeds according to the predictions of the model.

\subsection{Step alignment across models}
\label{sec:2.4}

\subsubsection{Alignment by log-SNR}
\label{sec:2.4.1}

Step numbers of the inversion cannot be compared between models: even with the same 50 steps, steps with the same number contain different amounts of noise if the noise schedules differ. The intermediate state at each step was therefore characterised by the ratio of the image component to the noise component, and steps with similar values of this ratio were matched between models. From the forms of the intermediate states in \S\ref{sec:2.3.2} and \S\ref{sec:2.3.3}, the logarithm of the ratio of the squared coefficient of the image component to the squared coefficient of the noise component (the signal-to-noise ratio, SNR) is, following \citet{kingma2021variational},
\begin{equation}\label{eq:logsnr}
\lambda = \ln \frac{\bar{\alpha}_t}{1 - \bar{\alpha}_t} \quad \text{(DDIM models)}, \qquad
\lambda = 2 \ln \frac{1 - \sigma}{\sigma} \quad \text{(flow-matching models)}.
\end{equation}
This value is called the log-SNR and denoted by $\lambda$. The larger $\lambda$ is, the more the image component dominates; at $\lambda = 0$ the coefficients of the two components are equal; and the smaller $\lambda$ is, the more the noise dominates. Before the first inversion step ($\bar{\alpha} = 1$ or $\sigma = 0$), $\lambda = +\infty$, and at the final step of the flow-matching models ($\sigma_N = 1$), $\lambda = -\infty$. The values of $\lambda$ at all steps of each model are included in the public data. For the latent-space models, $\bar{\alpha}$ and $\sigma$ are defined on the latent representation, so $\lambda$ represents the noise level of the latent representation and does not correspond one to one to the noise level of the decoded image.

\subsubsection{Representative step}
\label{sec:2.4.2}

For comparisons between models, target values of the log-SNR were set at intervals of 2 from $+6$ to $-6$, and for each model the step whose $\lambda$ is closest to each target value (the representative step) was selected. Because the actual $\lambda$ does not equal the target value, the numbers of the representative steps and their actual $\lambda$ are given in supplementary material, table S2. In what follows, a value written as, for example, $\lambda = 0$ denotes a target value and refers to its representative step.

\subsection{Metrics}
\label{sec:2.5}

\subsubsection{Change map}
\label{sec:2.5.1}

The difference between the luminance image $L_k$ at step $k$ of the inversion and the luminance image before the first inversion step, $L_0$, is defined as the change map
\begin{equation}\label{eq:delta}
\Delta_k = L_k - L_0.
\end{equation}
$L_0$, not the stimulus, is used as the reference so that $\Delta_k$ represents only the change due to the inversion.

\subsubsection{\texorpdfstring{Direction and magnitude: $S$, $d'$ and direction agreement rate}{Direction and magnitude: S, d' and direction agreement rate}}
\label{sec:2.5.2}

\paragraph{Primary metric $S$.} For each stimulus, a scalar $S$ was computed from $\Delta_k$ in measurement windows defined for each illusion, with the direction of the human percept (\S\ref{sec:2.1.3}) taken as positive. $S$ is a difference in the change map between regions with the same physical luminance or between positions within one uniform region; it is positive if the change is in the human direction and negative if it is in the opposite direction. $\bar{\Delta}(\cdot)$ denotes the mean over all pixels of a region. For the 64-px stimuli, all pixel constants used to place the windows were divided by 8, except for the edge rows of GI (below). The placement of the measurement windows (and of the corridor windows for the Hermann grid) is shown in figure~\ref{fig:M-1}.
\begin{itemize}
\item \textbf{Mach bands.} From the column profile (obtained by averaging $\Delta_k$ over all rows for each column), the mean of each of the three zones (the dark plateau, the ramp and the light plateau) is subtracted within that zone, and 8-px-wide windows are placed on the plateaus immediately outside the two knees. $S$ is the mean in the window at the light knee minus the mean in the window at the dark knee.
\item \textbf{Chevreul illusion.} For each of the three inner steps, a straight line is fitted to the column profile of $\Delta_k$ within the step, and its slope multiplied by $(w - 1)$ (the difference between the fitted values at the right and left ends of the step) is computed. $S$ is the mean over the three steps, multiplied by a sign such that, for a staircase that ascends from left to right, a decrease from left to right is positive.
\item \textbf{Hermann grid.} Each of the four intersections (the square regions of side $w$ where two corridors overlap) is a window, and the mean of their $\bar{\Delta}$ is computed. For comparison, a corridor window of the same size is placed at the middle of each corridor segment between an intersection and the image edge (eight windows). $S$ is the mean over the intersection windows minus the mean over the corridor windows, multiplied by a sign such that a change of the intersections towards the luminance of the inner squares is positive.
\item \textbf{SBC.} The measurement windows are the two patches. $S$ is $\bar{\Delta}$ of the patch on the dark half-field minus $\bar{\Delta}$ of the patch on the light half-field.
\item \textbf{White's illusion.} The measurement windows are the two patches. $S$ is $\bar{\Delta}$ of the patch on the dark stripe minus $\bar{\Delta}$ of the patch on the light stripe.
\item \textbf{GI.} For each row $y$ of the test field, the row profile of $\Delta_k$ is projected onto a sinusoid with the same period and phase as the inducing grating:
\begin{equation}\label{eq:gi-projection}
S_{\mathrm{row}}(y) = -\eta \cdot \frac{2}{W} \sum_{x=0}^{W-1} \Delta_k(x, y) \sin\left(\frac{2\pi (x - s)}{P}\right),
\end{equation}
where $W$ is the image width and $\eta$, $s$ and $P$ are the sign, shift and period of the grating in equation~\eqref{eq:gi-grating}. The sign $-\eta$ makes a modulation in counterphase to the inducing grating positive. $S$ is the mean of $S_{\mathrm{row}}$ over the rows of the test field excluding one row at the top edge and one row at the bottom edge (one row each also for the 64-px stimuli). The edge rows are excluded because the response of an isotropic DoG is in phase with the inducing grating only in the edge rows, opposite in sign to the inner rows of the test field.
\end{itemize}

\paragraph{Secondary metric $d'$.} To test whether $S$ exceeds chance fluctuation, a pseudo-$S$ was computed by replacing the measurement windows with non-overlapping control tiles of the same size outside the illusion regions (figure~\ref{fig:M-1}; for GI, by projecting the test-field rows onto sinusoids differing from the inducing grating by $\pm 1$ to $\pm 4$ cycles per image width). With $\sigma_{\mathrm{ctrl}}$ denoting the standard deviation of the pseudo-$S$ across the control tiles (or sinusoids),
\begin{equation}\label{eq:dprime}
d' = \frac{S}{\sigma_{\mathrm{ctrl}}}
\end{equation}
was evaluated against an indicative threshold of $|d'| > 2$ applied to the median over at least the 12 stimuli of one width. $d'$ is undefined when the change within the control tiles remains within float16 rounding error, or at the largest width of four illusions, where the control tiles cannot be placed. The pseudo-$S$ of each illusion, these cases and a check of the threshold with noise images are given in supplementary material, section G.2.

\paragraph{Exclusion from the summaries.} Two kinds of conditions were excluded from the summaries. The first are the conditions in which, for the latent-space models, the primary variable is smaller than the VAE cell (8~px) (below-cell conditions: $w = 4$~px for Mach bands, the Chevreul illusion, the Hermann grid and White's illusion, and $a = 4$~px for SBC; the narrower Mach-band ramps are excluded as narrow-ramp conditions, below). Structures smaller than a cell are changed by the encoding and decoding of the VAE alone (supplementary material, table S3). This change is not included in $\Delta_k$ (\S\ref{sec:2.5.1}). In these conditions, however, the luminance arrangement of $L_0$, the starting point of the inversion, already differs from the stimulus, so $\Delta_k$ cannot be read as a response to the designed stimulus. $S$ is computed for these conditions but is not included in summaries such as the direction agreement rate. The second are the Mach-band conditions with a ramp width of 2~px or less in 512-px-equivalent pixels (\S\ref{sec:2.1.2}) (narrow-ramp conditions: $w \le 2$~px for the 512-px stimuli and $w = 0$ for the 64-px stimuli). With the conversion of 32~px/deg (\S\ref{sec:2.6}), these correspond to ramps narrower than about 4~arcmin and to the step edge, and human observers do not see the bands in this range~\citep{ross1989conditions,ratliff1984why}.

\paragraph{Direction agreement rate.} As a summary of $S$, the proportion of stimuli with $S > 0$ among the stimuli of the main set (other than the excluded conditions) for each model, illusion and representative step is called the direction agreement rate. The direction agreement rate shows how wide the range of conditions is over which the change agrees with the human direction, and the magnitude of the change is shown by the value of $S$.

\paragraph{Comparison with human measurements.} For SBC, White's illusion and GI, $S$ at $c = 1.00$ (mean over the four replicates) was compared with the brightness-matching magnitudes of the two observers of \citet{blakeslee1999multiscale} (inducing contrast 100\%) at their stimulus sizes, converting pixels to visual angle at 32~px/deg (\S\ref{sec:2.6}; 512-px-equivalent pixels for the 64-px stimuli, \S\ref{sec:2.1.2}); $S$ was taken to exceed the human value when it exceeded the larger observer's value. For SBC, the 1$^\circ$/3$^\circ$ patch-size ratio of $S$ (computed when both values are positive) was also compared with the human ratio and with the same ratio for ODOG, which represents the DoG account (\S\ref{sec:2.6}). The values, including those at 16 and 64~px/deg, are given in supplementary material, table S4; the interpolation between levels is described in supplementary material, section C.

\subsubsection{Form and scale: comparison with the outputs of DoG-family models}
\label{sec:2.5.3}

Even if the sign of $S$ agrees with the human direction, the change does not necessarily have the same spatial form as the outputs of DoG-family models. For example, a change that increases the luminance of the whole patch uniformly and a change that increases the luminance only along the inside of the patch border both make $S$ positive. The correlation between $\Delta_k$ and the outputs of DoG-family models was therefore computed in a local region $K_1$ surrounding the features of the illusion (the knees, the edges between steps, the intersections, the patches and the test field; the feature neighbourhood, figure~\ref{fig:M-1}), and the size of the DoG that gives the highest correlation was determined. In the example above, the former change is close to the output of a large DoG and the latter to that of a small DoG.

Before computing the correlation, the change determined by the stimulus luminance alone was removed from $\Delta_k$. As the inversion proceeds, the coefficient of the image component ($\sqrt{\bar{\alpha}_t}$ or $1 - \sigma$; \S\ref{sec:2.3}) becomes smaller than 1, so $\Delta_k$ contains a reduction in contrast determined only by the stimulus luminance at each pixel (not necessarily linear in luminance for the latent-space models). This change does not depend on the surroundings, and if it were left in, the correlation would depend on its magnitude. The residual change $\Delta_k^{\perp}$, obtained by subtracting, for each value of the stimulus luminance, the mean of $\Delta_k$ over all pixels in the image with that luminance, was therefore used for the comparison. The same processing was applied to the outputs of the DoG-family models used for the comparison. $S$ and $d'$ are not affected by this change, because they are computed from differences between regions of equal luminance or from changes and spread within a region of equal luminance.

\paragraph{Waveform correlation.} The Pearson correlation between $\Delta_k^{\perp}$ and the output of a DoG-family model is written as $r_{K1}$. For the illusions that are uniform in the vertical direction (Mach bands and the Chevreul illusion), the correlation was taken between column profiles, and for the others between the pixels within the windows; when $K_1$ consists of several windows, they were concatenated and a single correlation was computed. For Mach bands, each column of the ramp has a luminance different from the plateaus and from the other columns, so subtracting the mean for each luminance value makes $\Delta_k^{\perp}$ of the ramp nearly 0, and the correlation is determined by the change in the plateaus outside the knees. The models compared are the single-scale isotropic DoGs and ODOG, LODOG (locally normalized ODOG) and FLODOG (frequency-specific locally normalized ODOG)~\citep{robinson2007explaining} (\S\ref{sec:2.6}).

\paragraph{Effective scale.} To estimate the spatial size of $\Delta_k^{\perp}$ when it resembles the output of a DoG, $r_{K1}$ was computed with each of the seven outputs of the single-scale isotropic DoG (\S\ref{sec:2.6}). To estimate the scale between the $\sigma_c$ values, which are spaced in factors of two, a quadratic function of $\log_2 \sigma_c$ was fitted to the three points at the $\sigma_c$ with the largest $r_{K1}$ and its two neighbours, and $2^{v}$, where $v$ is the value of $\log_2 \sigma_c$ at the vertex, was taken as the effective scale $\sigma_{\mathrm{eff}}$. When the maximum was at either end (1 or 64~px), no fit was made, and the fact that the maximum was at the end was recorded. For stimuli with low correlations, the $\sigma_c$ at which the maximum occurs is determined by chance. $\sigma_{\mathrm{eff}}$ was therefore reported only for stimuli whose largest of the seven $r_{K1}$ values ($r_{\max}$) was 0.5 or more, and the proportion of stimuli with $r_{\max} \ge 0.5$ was also recorded. The sensitivity to this threshold is shown in supplementary material, section D.1.

\paragraph{Comparison with the spatial distribution of the human percept.} For the Chevreul illusion, $S$ is positive both for a gradient across the step, as in the human percept (\S\ref{sec:2.1.3}), and for a change confined to the two ends of the step. These were distinguished by how $r_{K1}$ varies with $\sigma_c$: from a $\sigma_c$ whose output remains at the edges to a larger one whose output extends into the step, $r_{K1}$ increases for a gradient and decreases for a change confined to the ends. Because this judgment uses the correlation with DoGs, it was made only for the combinations that met the form criterion (\S\ref{sec:2.8}), at step widths of 32 and 64~px (512-px-equivalent), which span the human measurements at 1$^\circ$~\citep{peromaa2004separation} and 1.45$^\circ$~\citep{kusaka1982suppression} at 32~px/deg (supplementary material, section G.3).

\subsection{DoG-family baselines}
\label{sec:2.6}

DoG-family models were applied to the same stimuli to determine the levels of the primary variable at which they give the human direction for the present stimulus geometry (evaluated with $S$; \S\ref{sec:2.5.2}) and to provide the templates for the waveform correlation (\S\ref{sec:2.5.3}). Two groups were used:
\begin{itemize}
\item \textbf{Single-scale isotropic DoGs.} A Gaussian with standard deviation $\sigma_c$ minus one with $2\sigma_c$ (the ratio of \citet{blakeslee1997similar}), each normalised to unit sum, at seven scales, $\sigma_c = 1, 2, 4, 8, 16, 32$ and $64$~px (also used to estimate $\sigma_{\mathrm{eff}}$; \S\ref{sec:2.5.3}).
\item \textbf{Published multiscale models.} ODOG~\citep{blakeslee1999multiscale}, and LODOG and FLODOG~\citep{robinson2007explaining}, computed with \texttt{multyscale}~\citep{vincent2021history}; their filter sizes, defined in visual angle, were converted at 32~px/deg, the default of \texttt{stimupy}. ODOG is the reference of the width-dependence criterion (\S\ref{sec:2.8}) and of the SBC size ratio (\S\ref{sec:2.5.2}).
\end{itemize}
Because $S$ compares regions or positions of equal luminance (\S\ref{sec:2.5.2}) and $r_{K1}$ subtracts the mean per luminance value (\S\ref{sec:2.5.3}), a predicted brightness map gives the same values as a predicted change from the stimulus, so the baseline outputs were used directly in place of $\Delta_k$. Following \S\ref{sec:2.1.2}, the 64-px stimuli were filtered after $8\times$ nearest-neighbour upsampling and averaged back to 64~px (padding and resampling details in supplementary material, section G.4), so $\sigma_c$ and $\sigma_{\mathrm{eff}}$ for the 64-px stimuli are in 512-px-equivalent pixels.

\subsection{Analysis of the shift series}
\label{sec:2.7}

For the shift series (\S\ref{sec:2.1.4}), $S$ at the representative steps (\S\ref{sec:2.4}) was evaluated as a function of the shift, with the same exclusions as in \S\ref{sec:2.5.2}. Shift dependence was quantified by the relative variation of $S$, the standard deviation divided by the root mean square over the shifts (0 when $S$ does not change with the shift, approaching 1 as the variation dominates). To relate the variation to the processing units, the fraction of its variance accounted for by a component repeating every $q$~px was computed, the component being obtained by averaging $S$ over shifts congruent modulo $q$; $q = 8$~px corresponds to the cells of the latent-space models (512-px stimuli only) and $q = 2$~px to the parity of pixels. If $S$ varies independently from shift to shift, this fraction has the expected value $(q - 1)/(n - 1)$ for $n$ shifts (about 47\% for $q = 8$~px and 7\% for $q = 2$~px at $n = 16$; 14\% for $q = 2$~px at $n = 8$).

\subsection{Criteria}
\label{sec:2.8}

Five criteria were applied to each model--illusion combination. All criteria exclude the below-cell and narrow-ramp conditions (\S\ref{sec:2.5.2}); the position criterion is evaluated on the shift series and the others on the main set.
\begin{itemize}
\item \textbf{Direction.} The direction agreement rate (\S\ref{sec:2.5.2}) is 0.75 or higher.
\item \textbf{Chance.} The median $d'$ over the stimuli for which $d'$ is defined exceeds $+2$ (i.e., in the human direction).
\item \textbf{Width dependence.} At every level of the primary variable at which ODOG gives the human direction (the $S$ of ODOG is positive for at least half of the stimuli at that level), the mean $S$ of the model (over the main-set stimuli at that level) is not negative. Levels at which ODOG gives the opposite direction are not used.
\item \textbf{Position.} At every level of the shift series (\S\ref{sec:2.7}), the sign of $S$ is the same at all shifts (all positive or all negative).
\item \textbf{Form.} At every contrast, at least half of the stimuli have $r_{\max} \ge 0.5$ (\S\ref{sec:2.5.3}).
\end{itemize}

The width-dependence and form criteria check whether the change agrees with the DoG account: ODOG (at 32~px/deg; \S\ref{sec:2.6}) gives the levels of the primary variable at which the human direction is predicted, and the single-scale DoGs give the spatial form of the change and its scale. The width-dependence criterion is evaluated from the sign of the mean $S$ alone and does not ask whether $S$ at that level exceeds chance fluctuation. Because the direction criterion refers to the human direction, levels at which ODOG gives the opposite direction are also included in the direction agreement rate.

The comparisons with human measurements (the magnitude and the SBC ratio of \S\ref{sec:2.5.2}, and the distribution for the Chevreul illusion in \S\ref{sec:2.5.3}) are not included in the criteria. The direction of the human percept is established in the literature for all six illusions (\S\ref{sec:2.1.3}), but measurements of the magnitude and of the distribution are limited to some illusions and sizes and cannot be applied in the same way to all combinations.

\section{Results}
\label{sec:3}

\subsection{Behaviour of the DoG-family baselines}
\label{sec:3.1}

\begin{figure}[tbp]
\centering
\includegraphics{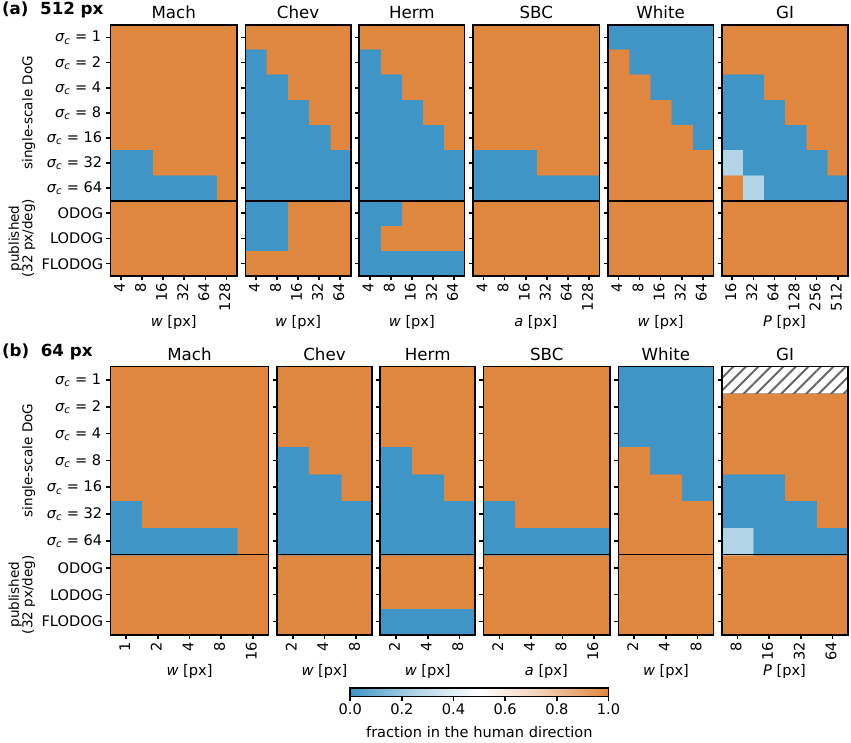}
\caption{Fraction of main-set stimuli (table~\ref{tab:M-1}; narrow-ramp conditions excluded, \S\ref{sec:2.5.2}) with baseline output $S > 0$ on (a) the 512-px and (b) the 64-px stimuli; intermediate values arise where the sign changes across shifts. Rows: single-scale isotropic DoGs ($\sigma_c$ = 1--64~px, top) and published multiscale models at 32~px/deg (bottom). In (b), the primary variable is in pixels of the 64-px image, whereas $\sigma_c$ is in 512-px-equivalent pixels in both panels (one 64-px pixel corresponds to $\sigma_c = 8$; \S\ref{sec:2.1.2} and \S\ref{sec:2.6}). Hatched entries: response at numerical zero ($\sigma_c = 1$, GI, panel b). Illusion abbreviations and variable symbols as in table~\ref{tab:M-1}.}
\label{fig:R-1}
\end{figure}

Figure~\ref{fig:R-1} shows the sign of the outputs of the DoG-family baselines at each level of the primary variable; the signs do not depend on contrast because the single-scale DoGs are linear and contrast scaling is cancelled by the normalisation in ODOG, LODOG and FLODOG. For the single-scale DoGs (with $w$ in 512-px-equivalent pixels; \S\ref{sec:2.1.2}), the output was in the human direction only at $\sigma_c < w/2$ for the Chevreul illusion and the Hermann grid and only at $\sigma_c \ge w/2$ for White's illusion; at a given $w$, therefore, no $\sigma_c$ gave the human direction for all three illusions.

Of the published multiscale models, ODOG gave the human direction at all widths for Mach bands, SBC, White's illusion and GI, and for the Chevreul illusion and the Hermann grid at $w \ge 16$~px on the 512-px stimuli and at all three widths of the 64-px stimuli ($w$ = 2--8~px, i.e. 16--64~px). LODOG differed from ODOG only in also giving the human direction for the Hermann grid at $w = 8$~px, and FLODOG gave the human direction at all widths for the Chevreul illusion but the opposite direction at all widths for the Hermann grid.

\subsection{Overview of direction agreement}
\label{sec:3.2}

\begin{figure}[tbp]
\centering
\includegraphics{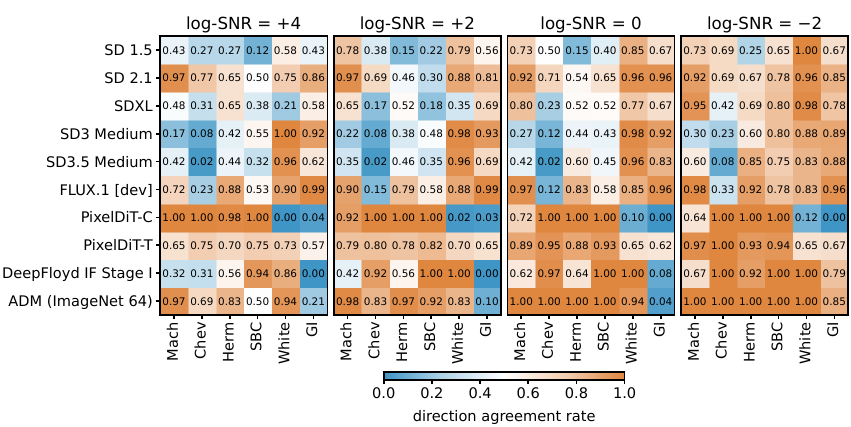}
\caption{Direction agreement rate (fraction of main-set stimuli with $S > 0$; below-cell and narrow-ramp conditions excluded, \S\ref{sec:2.5.2}) for each model and illusion at the steps nearest log-SNR = +4, +2, 0 and $-2$ (all seven points from +6 to $-6$ in supplementary material, figure S1). Illusion abbreviations as in table~\ref{tab:M-1}.}
\label{fig:R-2}
\end{figure}

Figure~\ref{fig:R-2} shows the direction agreement rates at $\lambda = +4$, $+2$, $0$ and $-2$, selected from the seven target points from $+6$ to $-6$ (supplementary material, figure S1). At $\lambda = +6$, changes remained within rounding error for some illusions in five models, precluding comparison with chance fluctuation (\S\ref{sec:2.5.2}), whereas comparison was possible for all combinations from $\lambda = +4$ onwards; by $\lambda = -4$, the half-field luminance difference in decoded SBC images ($c = 1.00$) had fallen below half of the stimulus value in all ten models (medians 0.15--0.40; supplementary material, figure S2), so $\lambda = -4$ and below are not shown.

Rates generally rose as the inversion proceeded, reaching 0.75 or higher (the threshold of the direction criterion; \S\ref{sec:2.8}) for at least four illusions in seven models at $\lambda = -2$. At $\lambda = +4$, $+2$ and $0$, however, which models reached 0.75 varied by illusion, and no division by formulation or space held across the six illusions. Whereas the four pixel-space models reached 0.75 from $\lambda = +2$ onwards for the Chevreul illusion and SBC while all six latent-space models remained below 0.75 at $\lambda = +2$ and $0$, the pattern reversed for GI (four latent-space models at 0.75 or higher by $\lambda = 0$ versus below 0.50 up to $\lambda = 0$ in three pixel-space models). Models sharing both formulation and space also diverged (for Mach bands and the Hermann grid, FLUX.1 [dev] reached 0.75 from $\lambda = +2$ onwards whereas SD3 Medium stayed below 0.50 up to $\lambda = 0$). At $\lambda = 0$, White's illusion was the only illusion for which eight models reached 0.75 (versus five for Mach bands and four for the others).

From \S\ref{sec:3.3} onwards, the results and the evaluation against the criteria (\S\ref{sec:3.6}) are presented at $\lambda = 0$, where the image and noise coefficients are equal (\S\ref{sec:2.4.1}).

\subsection{Magnitude of the change and its dependence on the primary variable}
\label{sec:3.3}

Figure~\ref{fig:R-3} and table~\ref{tab:R-1} give $S$ and $d'$, respectively, across levels of the primary variable at $\lambda = 0$; comparisons with human magnitudes (\S\ref{sec:2.5.2}, at $c = 1.00$ and 32~px/deg) use the values in supplementary material, table S4.

\subsubsection{Local edge effects}
\label{sec:3.3.1}

\paragraph{Mach bands.} In the six latent-space models, $S$ varied approximately monotonically with $w$ with mixed signs across models; only SD 2.1 had $|d'| > 2$ at all widths, whereas the other five had $|S| \le 0.032$ (figure~\ref{fig:R-3}, table~\ref{tab:R-1}). The two PixelDiT models and ADM had positive $S$ at all widths, whereas DeepFloyd IF Stage I changed from negative at $w$ = 1--2~px to positive at $w \ge 4$~px ($|d'| > 2$ at every width).

\paragraph{Chevreul illusion.} $S$ was negative at all widths in SDXL, SD3 Medium, SD3.5 Medium and FLUX.1 [dev] ($|d'| > 2$ across defined widths in the first three; table~\ref{tab:R-1}), and at $w$ = 8--16~px in SD 1.5 and $w = 8$~px in SD 2.1. At $w = 8$~px, the VAE stage alone ($L_0 - x_0$) already gave negative $S$ in all six latent-space models, exceeding in magnitude the subsequent change at $\lambda = 0$ in SD 1.5 and SD 2.1 ($-0.067$ and $-0.064$, supplementary material, table S3, versus $-0.021$ and $-0.014$, figure~\ref{fig:R-3}). All four pixel-space models had positive $S$ at every width, an order of magnitude larger in PixelDiT-C than in the other models ($0.99$ at $w = 4$~px), though PixelDiT-T reached $d' > 2$ only at $w = 32$~px.

\paragraph{Hermann grid.} Apart from PixelDiT-C (positive at all widths), the 512-px models showed small $|S|$ ($\le 0.09$) of mixed sign, with $|d'| > 2$ in only a few conditions (table~\ref{tab:R-1}). DeepFloyd IF Stage I and ADM peaked at $w = 2$~px; the positive means of DeepFloyd IF Stage I at $w = 4$ and 8~px were due to the stimuli at $c = 1.00$ (\S\ref{sec:3.3.3}).

\subsubsection{Large-scale context effects}
\label{sec:3.3.2}

\paragraph{SBC.} Except for FLUX.1 [dev] (negative at $a \le 8$~px), $S$ decreased with patch size $a$. SD 1.5, SDXL, SD3 Medium and SD3.5 Medium gave $S > 0$ only at $a \le 8$ or 16~px ($|d'| \le 2$ at larger $a$), whereas SD 2.1 and the four pixel-space models were positive at all widths ($|d'| \le 2$ at $a$ = 32--64~px in PixelDiT-T). At the patch sizes of the human measurements (1$^\circ$ and 3$^\circ$), no model exceeded the human values ($0.18$--$0.22$ and $0.11$--$0.13$); among the three models with $|d'| > 2$ at both sizes (supplementary material, section C), the 1$^\circ$/3$^\circ$ ratio was $3.9$ for DeepFloyd IF Stage I, $7.4$ for ADM and $2.8$ for PixelDiT-C, exceeding both the human ratio ($1.6$--$1.7$) and that of ODOG ($1.8$).

\paragraph{White's illusion.} At $w \ge 8$~px in the six latent-space models and across all widths in DeepFloyd IF Stage I and ADM, $S$ was positive and decreased with $w$, whereas PixelDiT-C was negative at all widths ($|d'| > 2$) and PixelDiT-T had $|d'| \le 2$ at all widths (table~\ref{tab:R-1}). At the stripe widths of the human measurements (1$^\circ$ and 2$^\circ$, i.e. $w = 32$ and 64~px in the 512-px stimuli), no model exceeded the human values ($0.04$--$0.05$); the large values of the latent-space models at $w = 8$~px correspond to 0.25$^\circ$, narrower than in the human measurements.

\paragraph{GI.} In the six latent-space models, $S$ peaked at $P$ = 32--64~px ($d' > 2$ at $P$ = 16--64~px) and fell near zero or became negative at $P \ge 256$~px ($|d'| \le 2$). PixelDiT-C, DeepFloyd IF Stage I and ADM were negative at all periods ($|d'| > 2$), whereas PixelDiT-T was near zero except for a small positive value at $P = 16$~px. At the period of the human measurements (8$^\circ$), no model exceeded the human value ($0.03$--$0.04$).

\subsubsection{Dependence on contrast}
\label{sec:3.3.3}

When the contrasts were examined separately, for the six latent-space models the sign of $S$ was opposite between $c = 0.50$ and $c = 1.00$ in 48 of 168 conditions (six models $\times$ levels of the primary variable), with most of them in SBC (19 of 30 conditions) and Mach bands (10 of 30 conditions). For the other four models, this occurred in 8 of 110 conditions. In addition, for the Hermann grid in DeepFloyd IF Stage I, $S$ at $w = 4$ and 8~px was large and positive only at $c = 1.00$ ($0.34$ and $0.18$), whereas it was near 0 at $c = 0.50$ and 0.75 ($-0.011$ to $0.004$).

\begin{figure}[tbp]
\centering
\includegraphics{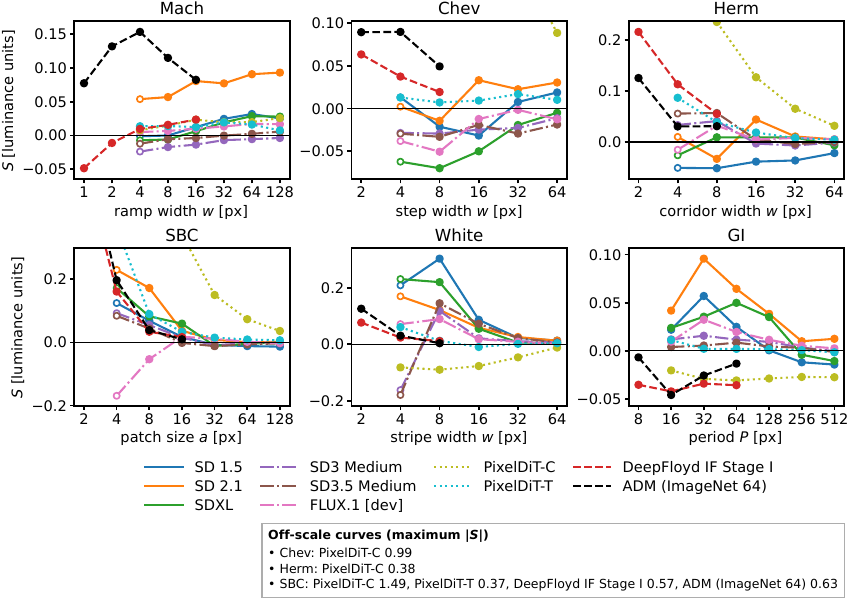}
\caption{Mean $S$ (luminance units, 0--1) over the main set versus the primary variable at the step nearest log-SNR = 0 (for the 64-px models, in pixels of the 64-px image; \S\ref{sec:2.1.2}). Line styles mark model groups: solid, latent-space DDIM; dash-dot, latent-space flow matching; dotted, 512-px pixel space; dashed, 64-px pixel space. Open markers: below-cell conditions (excluded from summaries); narrow-ramp conditions are omitted (\S\ref{sec:2.5.2}). Curves that exceed the y-range of a panel are listed with their maximum $|S|$ in the box below the legend. Illusion abbreviations as in table~\ref{tab:M-1}.}
\label{fig:R-3}
\end{figure}

\begin{table}[tbp]
\caption{Median $d'$ over the main set at the step nearest log-SNR = 0, with the minimum and maximum of the per-width medians in brackets (below-cell, narrow-ramp and undefined-$d'$ conditions excluded; \S\ref{sec:2.5.2}). Illusion abbreviations as in table~\ref{tab:M-1}.}
\label{tab:R-1}
\centering
\footnotesize
\setlength{\tabcolsep}{2pt}
\begin{tabular}{@{}lcccccc@{}}
\toprule
Model & Mach & Chev & Herm & SBC & White & GI \\
\midrule
SD 1.5 & \phantom{$-$}1.2 & \phantom{0}$-$2.2 & \phantom{0}$-$1.7 & \phantom{0}$-$0.2 & \phantom{$-$0}3.6 & \phantom{$-$0}3.2 \\
 & \phantom{$-$0}[0.5,\,\phantom{$-$0}1.6] & \phantom{0}[$-$7.7,\,\phantom{$-$0}0.8] & [$-$2.7,\,\phantom{0}$-$0.7] & [$-$1.3,\,\phantom{0}1.4] & \phantom{$-$0}[2.1,\,\phantom{$-$0}4.9] & \phantom{0}[$-$2.0,\,\phantom{$-$}29.3] \\[2pt]
SD 2.1 & \phantom{$-$}4.5 & \phantom{$-$0}1.4 & \phantom{$-$0}0.3 & \phantom{$-$0}1.0 & \phantom{$-$0}2.1 & \phantom{$-$0}8.9 \\
 & \phantom{$-$0}[4.3,\,\phantom{$-$0}5.5] & \phantom{0}[$-$1.4,\,\phantom{$-$0}4.4] & [$-$0.5,\,\phantom{$-$0}1.1] & [$-$0.1,\,\phantom{0}2.7] & \phantom{$-$0}[1.7,\,\phantom{$-$0}2.4] & \phantom{$-$0}[0.3,\,\phantom{$-$}27.8] \\[2pt]
SDXL & \phantom{$-$}4.5 & $-$32.5 & \phantom{$-$0}0.8 & \phantom{$-$0}0.2 & \phantom{$-$0}2.5 & \phantom{$-$0}7.3 \\
 & \phantom{0}[$-$1.7,\,\phantom{$-$0}7.1] & [$-$59.5,\,\phantom{0}$-$5.7] & [$-$0.2,\,\phantom{$-$0}1.1] & [$-$1.1,\,\phantom{0}4.4] & \phantom{$-$0}[1.3,\,\phantom{$-$0}7.4] & \phantom{0}[$-$0.5,\,\phantom{$-$}20.0] \\[2pt]
SD3 Medium & $-$1.7 & \phantom{0}$-$8.4 & \phantom{0}$-$0.0 & \phantom{0}$-$0.4 & \phantom{$-$0}2.8 & \phantom{$-$0}7.8 \\
 & \phantom{0}[$-$2.8,\,\phantom{0}$-$0.3] & \phantom{0}[$-$8.8,\,\phantom{0}$-$8.1] & [$-$1.8,\,\phantom{$-$0}4.0] & [$-$1.3,\,\phantom{0}1.3] & \phantom{$-$0}[2.0,\,\phantom{$-$0}7.9] & \phantom{$-$0}[0.1,\,\phantom{$-$}17.5] \\[2pt]
SD3.5 Medium & $-$0.2 & $-$10.1 & \phantom{$-$0}1.2 & \phantom{0}$-$1.1 & \phantom{$-$}10.2 & \phantom{$-$0}3.5 \\
 & \phantom{0}[$-$0.9,\,\phantom{$-$0}1.0] & [$-$18.9,\,\phantom{0}$-$4.3] & [$-$0.6,\,\phantom{$-$0}5.1] & [$-$1.9,\,\phantom{0}4.0] & \phantom{$-$0}[4.7,\,\phantom{$-$}11.6] & \phantom{0}[$-$0.3,\,\phantom{$-$}10.8] \\[2pt]
FLUX.1 [dev] & \phantom{$-$}2.1 & \phantom{0}$-$3.4 & \phantom{$-$0}2.1 & \phantom{$-$0}1.4 & \phantom{$-$0}6.1 & \phantom{$-$0}7.5 \\
 & \phantom{$-$0}[1.0,\,\phantom{$-$0}2.9] & [$-$15.3,\,\phantom{0}$-$0.7] & \phantom{$-$}[0.5,\,\phantom{$-$0}3.4] & [$-$4.8,\,\phantom{0}2.8] & \phantom{$-$0}[4.4,\,\phantom{$-$}10.3] & \phantom{$-$0}[1.0,\,\phantom{$-$}62.8] \\[2pt]
PixelDiT-C & \phantom{$-$}1.0 & \phantom{$-$}40.2 & \phantom{$-$}13.9 & \phantom{$-$}24.8 & $-$10.1 & $-$28.7 \\
 & \phantom{$-$0}[0.2,\,\phantom{$-$0}1.3] & \phantom{$-$}[17.9,\,\phantom{$-$}56.5] & \phantom{$-$}[9.0,\,\phantom{$-$}18.7] & \phantom{$-$}[6.7,\,37.4] & [$-$24.8,\,\phantom{0}$-$6.6] & [$-$71.9,\,\phantom{0}$-$9.1] \\[2pt]
PixelDiT-T & \phantom{$-$}1.5 & \phantom{$-$0}1.6 & \phantom{$-$0}1.5 & \phantom{$-$0}2.9 & \phantom{$-$0}0.4 & \phantom{$-$0}0.8 \\
 & \phantom{$-$0}[0.6,\,\phantom{$-$0}1.9] & \phantom{$-$0}[1.1,\,\phantom{$-$0}6.8] & \phantom{$-$}[0.7,\,\phantom{$-$0}6.2] & \phantom{$-$}[1.9,\,\phantom{0}9.9] & \phantom{0}[$-$0.7,\,\phantom{$-$0}1.5] & \phantom{0}[$-$3.4,\,\phantom{$-$0}9.7] \\[2pt]
DeepFloyd IF & \phantom{$-$}2.2 & \phantom{$-$}57.2 & \phantom{$-$0}6.2 & \phantom{$-$}17.1 & \phantom{$-$0}3.1 & \phantom{0}$-$5.2 \\
Stage I & [$-$15.6,\,\phantom{$-$0}8.6] & \phantom{$-$}[30.8,\,\phantom{$-$}73.1] & \phantom{$-$}[1.3,\,\phantom{$-$0}7.2] & \phantom{$-$}[6.9,\,33.7] & \phantom{$-$0}[2.5,\,\phantom{$-$0}4.0] & [$-$13.5,\,\phantom{0}$-$3.2] \\[2pt]
ADM & \phantom{$-$}9.0 & \phantom{$-$}39.1 & \phantom{$-$0}4.8 & \phantom{$-$}16.6 & \phantom{$-$0}3.9 & \phantom{0}$-$3.8 \\
(ImageNet 64) & \phantom{$-$0}[5.1,\,\phantom{$-$}12.8] & \phantom{$-$}[36.9,\,\phantom{$-$}40.3] & \phantom{$-$}[3.0,\,\phantom{$-$0}6.8] & \phantom{$-$}[3.7,\,40.1] & \phantom{$-$0}[2.3,\,\phantom{$-$0}5.0] & [$-$10.1,\,\phantom{0}$-$2.1] \\
\bottomrule
\end{tabular}

\end{table}

\subsection{Waveform correlation with DoG outputs and effective scale}
\label{sec:3.4}

Only DeepFloyd IF Stage I and ADM had more than one illusion in which at least half of the stimuli reached $r_{\max} \ge 0.5$ at $\lambda = 0$ (figure~\ref{fig:R-4}a, b; correlations with ODOG, LODOG and FLODOG are given in supplementary material, section D.2). In both models, $r_{K1}$ peaked at $\sigma_c$ = 1--2~px ($\sigma_{\mathrm{eff}} \le 1$~px in 512-px-equivalent pixels, at most one-eighth of a pixel of the 64-px image; figure~\ref{fig:R-4}c) for the Chevreul illusion ($r_{\max} \ge 0.5$ for all stimuli at every contrast) and for GI (despite negative $S$; \S\ref{sec:3.3.2}). At the two Chevreul step widths compared with the human percept ($w = 4$ and 8~px, i.e. 32 and 64~px in 512-px-equivalent pixels; \S\ref{sec:2.5.3}), $r_{K1}$ was lower at $\sigma_c = 4$~px than at $\sigma_c = 2$~px in both models (medians 0.40--0.79 against 0.62--0.94). For Mach bands, ADM showed the same peak ($\sigma_{\mathrm{eff}} \le 1$~px), whereas DeepFloyd IF Stage I had no clear peak ($\sigma_{\mathrm{eff}}$ varying widely with width). For SBC, both models reached $r_{\max} \ge 0.5$ in at least half of the stimuli overall but fewer than half at one contrast (25\% at $c = 0.75$ in DeepFloyd IF Stage I; 44\% at $c = 1.00$ in ADM), and neither reached half overall for the Hermann grid or White's illusion.

Among the six latent-space models, only Mach bands in SD 2.1 and the Chevreul illusion in SD 1.5 reached $r_{\max} \ge 0.5$ in at least half of the stimuli overall, and both fell below half at one contrast (40\% at $c = 1.00$ and 31\% at $c = 0.75$, respectively). The two PixelDiT models were almost uncorrelated with the DoG outputs for every illusion (median $r_{\max} \le 0.18$).

\begin{figure}[tbp]
\centering
\includegraphics{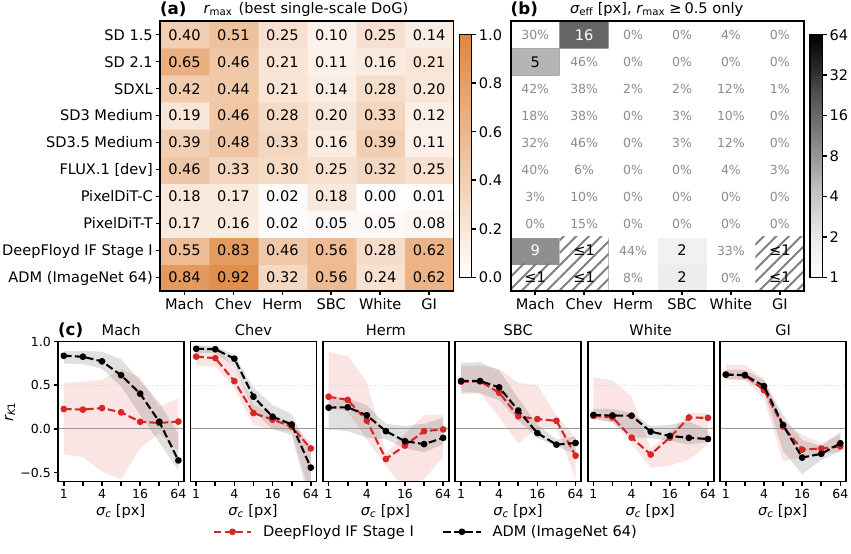}
\caption{Waveform correlation of the residual change $\Delta_k^{\perp}$ with single-scale isotropic DoGs at the step nearest log-SNR = 0 (main set; below-cell and narrow-ramp conditions excluded, \S\ref{sec:2.5.2}). (a) Median $r_{\max}$ (maximum of $r_{K1}$ over $\sigma_c$ = 1--64~px; \S\ref{sec:2.5.3}). (b) Median effective scale $\sigma_{\mathrm{eff}}$ (log scale; 512-px-equivalent pixels, \S\ref{sec:2.6}) over stimuli with $r_{\max} \ge 0.5$, shown where at least half of the stimuli reach 0.5 (SD 1.5, Chevreul: 50\%); otherwise the qualifying percentage is printed in grey. Hatched entries: more than half of the qualifying stimuli peak at $\sigma_c$ = 1 or 64~px (medians at either end printed as $\le 1$ or $\ge 64$). (c) Median $r_{K1}$ (lines) and interquartile range (bands) against $\sigma_c$ (512-px-equivalent pixels) for DeepFloyd IF Stage I and ADM. Illusion abbreviations as in table~\ref{tab:M-1}.}
\label{fig:R-4}
\end{figure}

\subsection{Shift dependence of the response}
\label{sec:3.5}

Table~\ref{tab:R-2} gives, for the shift series at $\lambda = 0$, the relative variation of $S$ over the shifts and the number of conditions in which $S$ had the same sign at every shift (\S\ref{sec:2.7}).

In the six latent-space models, the variation was large, and the sign of $S$ changed with the shift in 52 of 102 conditions (for example, from $-0.19$ to $+0.29$ for White's illusion at $w = 8$~px in SDXL). The median fraction of the variation that repeats every 8~px (for each illusion, over the conditions of the three models) was 73--98\% in SD 1.5, SD 2.1 and SDXL, so that $S$ changed with the position of the stimulus relative to the 8-px cells, whereas in SD3 Medium, SD3.5 Medium and FLUX.1 [dev] it was 95\% for the Hermann grid but 22--60\% for the other five illusions (about 47\% if $S$ varies independently from shift to shift; \S\ref{sec:2.7}). Because the main set uses the shifts of 0, 3 and 5~px, the mean of $S$ over these three shifts was compared with that over all 16 shifts at $c = 1.00$: the signs agreed in 95 of the 102 conditions, and in the other seven both values were within $\pm 0.01$, so the choice of shifts did not strongly bias the sign of the summaries of the main set.

For PixelDiT-C, $S$ had the same sign at every shift for five illusions (all except Mach bands) but changed greatly with the parity of the shift (median fraction repeating every 2~px, 79--91\%), whereas PixelDiT-T showed almost no such variation (2\%). For DeepFloyd IF Stage I and ADM, all 24 conditions had the same sign at every shift, although $S$ alternated with the parity of the shift for the Hermann grid and White's illusion in ADM and for SBC at $a = 4$~px in DeepFloyd IF Stage I.

\begin{table}[tbp]
\caption{Shift dependence of $S$ over the shift-series conditions (table~\ref{tab:M-1}; below-cell conditions excluded, \S\ref{sec:2.5.2}) at the step nearest log-SNR = 0: median relative variation of $S$ across shifts (\S\ref{sec:2.7}) and, in parentheses, the number of conditions with the same sign of $S$ at every shift ($k/n$). Per-condition values and the fractions of the variation repeating every 2 and 8~px are in the public data. Illusion abbreviations as in table~\ref{tab:M-1}.}
\label{tab:R-2}
\centering
\footnotesize
\setlength{\tabcolsep}{4pt}
\begin{tabular}{lcccccc}
\toprule
Model & Mach & Chev & Herm & SBC & White & GI \\
\midrule
SD 1.5 & 0.35 (1/2) & 0.71 (1/3) & 0.26 (2/3) & 0.83 (0/3) & 0.41 (2/3) & 0.62 (3/3) \\
SD 2.1 & 0.43 (1/2) & 0.94 (1/3) & 0.79 (0/3) & 0.71 (0/3) & 0.43 (2/3) & 0.37 (3/3) \\
SDXL & 0.40 (2/2) & 0.39 (2/3) & 0.84 (1/3) & 0.89 (0/3) & 0.92 (0/3) & 0.95 (1/3) \\
SD3 Medium & 0.23 (2/2) & 0.49 (2/3) & 0.57 (1/3) & 0.26 (3/3) & 0.27 (3/3) & 0.40 (2/3) \\
SD3.5 Medium & 0.76 (0/2) & 0.21 (2/3) & 0.67 (1/3) & 0.26 (2/3) & 0.34 (3/3) & 0.48 (1/3) \\
FLUX.1 [dev] & 0.56 (0/2) & 0.96 (0/3) & 0.98 (1/3) & 0.44 (2/3) & 0.66 (1/3) & 0.25 (2/3) \\
PixelDiT-C & 0.50 (2/3) & 0.42 (3/3) & 0.29 (3/3) & 0.34 (3/3) & 0.48 (3/3) & 0.41 (3/3) \\
PixelDiT-T & 0.13 (3/3) & 0.24 (3/3) & 0.26 (2/3) & 0.27 (3/3) & 0.45 (0/3) & 0.55 (0/3) \\
DeepFloyd IF Stage I & 0.12 (2/2) & 0.08 (2/2) & 0.02 (2/2) & 0.26 (2/2) & 0.15 (2/2) & 0.11 (2/2) \\
ADM (ImageNet 64) & 0.06 (2/2) & 0.06 (2/2) & 0.35 (2/2) & 0.04 (2/2) & 0.32 (2/2) & 0.34 (2/2) \\
\bottomrule
\end{tabular}

\end{table}

\subsection{Evaluation against the five criteria}
\label{sec:3.6}

Table~\ref{tab:D-1} gives, for each model--illusion combination, the criteria (\S\ref{sec:2.8}) not met at $\lambda = 0$. Of the 29 combinations that met the direction criterion, three met all five criteria: the Chevreul illusion in DeepFloyd IF Stage I, the Chevreul illusion in ADM and Mach bands in ADM. When the criteria were evaluated at each of the four points of \S\ref{sec:3.2}, the combinations that met all criteria at $\lambda = +4$ and $+2$ were among these three. At $\lambda = -2$, all three remained, and the combinations of SBC with DeepFloyd IF Stage I and ADM were added. For these two combinations at $\lambda = -2$, $S$ at $c = 1.00$ for the 1$^\circ$ patch (32~px/deg) was 0.53 for DeepFloyd IF Stage I and 0.45 for ADM, and the ratio of $S$ for the 1$^\circ$ patch to that for the 3$^\circ$ patch was 6.9 and 5.8, respectively (the human values and the ratio of ODOG are given in \S\ref{sec:3.3.2}).

\begin{table}[tbp]
\caption{Criteria not met at the step nearest log-SNR = 0 (\S\ref{sec:2.8}). \checkmark, all five criteria met; letters give unmet criteria: D, direction (rate $< 0.75$; figure~\ref{fig:R-2}); C, chance (median $d' \le 2$; table~\ref{tab:R-1}); W, width dependence (mean $S < 0$ at a level where ODOG at 32~px/deg gives the human direction; figures~\ref{fig:R-1} and~\ref{fig:R-3}); P, position (sign of $S$ changes across shifts; table~\ref{tab:R-2}); F, form ($r_{\max} \ge 0.5$ in $< 50\%$ of stimuli at some contrast; figure~\ref{fig:R-4} pools contrasts, and per-contrast fractions are in the public data). Illusion abbreviations as in table~\ref{tab:M-1}.}
\label{tab:D-1}
\centering
\footnotesize
\setlength{\tabcolsep}{4pt}
\begin{tabular}{lcccccc}
\toprule
Model & Mach & Chev & Herm & SBC & White & GI \\
\midrule
SD 1.5 & D\,C\,W\,P\,F & D\,C\,W\,P\,F & D\,C\,W\,P\,F & D\,C\,W\,P\,F & P\,F & D\,W\,F \\
SD 2.1 & P\,F & D\,C\,P\,F & D\,C\,P\,F & D\,C\,P\,F & P\,F & F \\
SDXL & W\,F & D\,C\,W\,P\,F & D\,C\,W\,P\,F & D\,C\,W\,P\,F & P\,F & D\,W\,P\,F \\
SD3 Medium & D\,C\,W\,F & D\,C\,W\,P\,F & D\,C\,W\,P\,F & D\,C\,W\,F & F & W\,P\,F \\
SD3.5 Medium & D\,C\,W\,P\,F & D\,C\,W\,P\,F & D\,C\,W\,P\,F & D\,C\,W\,P\,F & F & W\,P\,F \\
FLUX.1 [dev] & P\,F & D\,C\,W\,P\,F & P\,F & D\,C\,W\,P\,F & P\,F & P\,F \\
PixelDiT-C & D\,C\,P\,F & F & F & F & D\,C\,W\,F & D\,C\,W\,F \\
PixelDiT-T & C\,F & C\,F & C\,P\,F & F & D\,C\,W\,P\,F & D\,C\,W\,P\,F \\
DeepFloyd IF Stage I & D\,W & \checkmark & D\,F & F & F & D\,C\,W \\
ADM (ImageNet 64) & \checkmark & \checkmark & F & F & F & D\,C\,W \\
\bottomrule
\end{tabular}

\end{table}

\section{Discussion}
\label{sec:4}

\subsection{Principal findings}
\label{sec:4.1}

Across the 60 model--illusion combinations, those meeting the direction criterion varied by illusion and could not be grouped by formulation or space (\S\ref{sec:3.2}), and at $\lambda = 0$ all but three of them failed one or more of the chance, width-dependence, position and form criteria (table~\ref{tab:D-1}; \S\ref{sec:4.2}). The three were the Chevreul illusion in DeepFloyd IF Stage I and ADM and Mach bands in ADM (\S\ref{sec:4.3}). Although direction agreement rose as the inversion proceeded, only two more combinations met all five criteria at $\lambda = -2$ (\S\ref{sec:3.6}), indicating that most of the later increase did not come from changes that agree with the DoG account. Moreover, meeting the criteria is necessary but not sufficient for a reproduction of the human illusions, and for none of the five combinations that met them do the present results establish one (\S\ref{sec:4.5}).

\subsection{Agreement in direction versus agreement with the DoG account}
\label{sec:4.2}

Agreement in direction is necessary for a reproduction of the illusion but not sufficient: each of the other four criteria excluded combinations that agreed in direction (table~\ref{tab:D-1}).

\paragraph{Chance.} High direction agreement can arise from changes within chance fluctuation: PixelDiT-T met the direction criterion for four illusions but the chance criterion only for SBC (table~\ref{tab:D-1}).

\paragraph{Width dependence.} A single level can hide the dependence on the primary variable: for SBC, which weakens for larger patches in humans without disappearing~\citep{blakeslee1999multiscale} and remains positive in ODOG at all patch sizes, SD 1.5, SDXL, SD3 Medium and SD3.5 Medium gave $S > 0$ only at small $a$ (\S\ref{sec:3.3.2}) and would have appeared to agree if evaluated only at $a = 8$~px. Because this criterion uses the sign of the mean $S$ alone (\S\ref{sec:2.8}), negative values within chance fluctuation (such as GI at long periods in several latent-space models) also leave it unmet, although width dependence was never the sole unmet criterion (table~\ref{tab:D-1}).

\paragraph{Position.} In the six latent-space models, the sign of $S$ changed across shifts in about half of the conditions, following the 8-px cell period in SD 1.5, SD 2.1 and SDXL (\S\ref{sec:3.5}). Because the criterion requires only sign invariance, it does not exclude large variations in magnitude: PixelDiT-C met it for five illusions, even though its large values in figure~\ref{fig:R-3} changed greatly with a 1-px shift (\S\ref{sec:3.5}).

\paragraph{Form.} Form was the sole unmet criterion in 12 combinations, and only DeepFloyd IF Stage I and ADM met it for any illusion (\S\ref{sec:4.3}). White's illusion is the clearest example: eight models met the direction criterion at $\lambda = 0$ (\S\ref{sec:3.2}), but four failed the position criterion and the other four resembled neither a single-scale DoG nor the published multiscale models (\S\ref{sec:3.4}; supplementary material, table S6).

\subsection{DoG-like change shared by DeepFloyd IF Stage I and ADM}
\label{sec:4.3}

DeepFloyd IF Stage I and ADM were the only models whose changes resembled a single-scale DoG for more than one illusion (\S\ref{sec:3.4}), and for the Chevreul illusion both models met all five criteria. The scale of this change, however, was at or below the smallest scale of ODOG and did not extend to larger scales: $\sigma_{\mathrm{eff}}$ was 1~px or less (512-px-equivalent), against $\sigma_c = 1.06$~px for the smallest filter of ODOG at 32~px/deg, and the correlations with the published multiscale models, which combine several scales, were lower than with the single-scale DoG (0.41--0.70; supplementary material, table S6). Because the output of a DoG of this size in the 64-px stimuli is almost confined to the pixels adjacent to a luminance edge, meeting the form criterion shows only that changes of opposite sign were added to the pixels on the two sides of each edge.

The same peak at the smallest scales ($\sigma_c$ = 1--2~px) appeared for GI in both models and for Mach bands in ADM (\S\ref{sec:3.4}). Because two models that differ in the type of conditioning, the training data and the model size showed it, this form is not specific to one model, but which of their three shared properties (a pixel-space convolutional U-Net, DDIM noise prediction with the same cosine schedule, or 64-px processing) produces it cannot be determined with the present models. Operating in pixel space alone is not sufficient, because the median $r_{\max}$ of the two PixelDiT models was 0.18 or less for every illusion.

The results for the Hermann grid, White's illusion and GI, on the other hand, cannot be explained by this form. For the Hermann grid and White's illusion, fewer than half of the stimuli had changes resembling a DoG in either model (\S\ref{sec:3.4}), although $S$ for White's illusion was positive at all widths. For the 64-px stimuli of White's illusion, DoGs with $\sigma_c \le 4$~px give the opposite direction at all widths (figure~\ref{fig:R-1}b), so a change at the same small scale as for the Chevreul illusion would have made $S$ negative. The two models therefore added a change resembling a small-scale DoG for the Chevreul illusion and a different change for White's illusion, both in the human direction; what produced the latter cannot be determined from the present study.

For GI, the form of the change correlated best with the smallest-scale DoG, as for the Chevreul illusion, but $S$ was negative at all periods. This discrepancy can be explained by the correlation and $S$ being computed from different parts of the stimulus. In the 64-px GI stimuli, the response of the smallest-scale DoG ($\sigma_c$ = 1--2~px), with which the correlation was highest, is almost confined to the edge rows of the test field and the rows of the inducing grating outside them (the DoG with $\sigma_c = 1$~px does not respond in the inner rows and gives $S$ at numerical zero; hatched entries in figure~\ref{fig:R-1}b). Because $K_1$ includes rows above and below the test field (figure~\ref{fig:M-1}f), the correlation is determined mainly by the change in these rows. $S$, by contrast, is computed from the inner rows of the test field, excluding the edge rows (\S\ref{sec:2.5.2}). The form criterion met for GI (table~\ref{tab:D-1}) therefore reflects the change on both sides of the upper and lower edges of the test field, not an induced grating inside the test field, where $S$ was negative.

\subsection{Characteristics of the six latent-space models}
\label{sec:4.4}

The six latent-space models had two characteristics in common. First, the reversed response to the Chevreul illusion arose not only from VAE encoding and decoding (\S\ref{sec:3.3.1}; supplementary material, table S3) but also during the inversion itself: because $S$ is computed from $\Delta_k = L_k - L_0$, which excludes the change due to the VAE, the negative $S$ that exceeded chance fluctuation at all widths in SDXL, SD3 Medium and SD3.5 Medium (table~\ref{tab:R-1}) arose during the inversion. Second, the sign of $S$ often changed with the shift (\S\ref{sec:3.5}) and with the contrast (in particular for SBC and Mach bands; \S\ref{sec:3.3.3}), so a direction agreement rate near 0.5 may reflect responses whose sign changes rather than a weak response.

None of the combinations of the six latent-space models met all five criteria; in the three combinations that met the other four (White's illusion in SD3 Medium and SD3.5 Medium and GI in SD 2.1), form was not met (table~\ref{tab:D-1}). Because the two PixelDiT models, which have no VAE, did not show a DoG-like form either (\S\ref{sec:3.4}), the near absence of DoG-like change in the latent-space models cannot be attributed to the VAE alone.

\subsection{Comparison with human measurements}
\label{sec:4.5}

Because the five criteria refer to humans only for direction, they do not test the magnitude or spatial distribution of the percept. At 32~px/deg and $\lambda = 0$, no model exceeded the human magnitudes for SBC, White's illusion or GI~\citep{blakeslee1999multiscale} (\S\ref{sec:3.3.2}; supplementary material, table S4); the large values for the smallest SBC patches and for White's illusion at $w = 8$~px (figure~\ref{fig:R-3}) occurred at sizes smaller than those of the human measurements. For SBC in DeepFloyd IF Stage I and ADM, which missed only the form criterion at $\lambda = 0$ (passing at an $r_{\max}$ threshold of 0.4; supplementary material, section D.1) and met all five criteria at $\lambda = -2$, the 1$^\circ$/3$^\circ$ ratio exceeded the human and ODOG ratios at both $\lambda = 0$ and $-2$, and $S$ for the 1$^\circ$ patch at $\lambda = -2$ exceeded twice the human values (\S\ref{sec:3.3.2} and \S\ref{sec:3.6}). SBC in these two models therefore cannot be regarded as a reproduction of human SBC, even where all five criteria were met.

For the Chevreul illusion in DeepFloyd IF Stage I and ADM, which met all five criteria at $\lambda = 0$, $r_{K1}$ dropped from $\sigma_c = 2$ to 4~px at the step widths compared with the human measurements (\S\ref{sec:3.4}), so the change was not a gradient across the step, unlike the human percept~\citep{kusaka1982suppression,peromaa2004separation} (\S\ref{sec:2.5.3}); whether this difference reflects 64-px processing cannot be determined here.

The scope of these comparisons is limited. No human magnitudes matched to the present stimuli were available for Mach bands, the Chevreul illusion or the Hermann grid, and the matched data come from few observers (two for magnitude~\citep{blakeslee1999multiscale}; six and four for the Chevreul distribution, supplementary material, section G.3) and from stimuli that differ from the present ones in dimensions other than the primary variable (supplementary material, section C) and, for the Chevreul illusion, in the number of steps and the contrast. Moreover, because the visual angle of the model input is not defined, the 32~px/deg conversion is an assumption: at 16~px/deg several models, including DeepFloyd IF Stage I and ADM, exceeded the human values for SBC or White's illusion, whereas at 64~px/deg none did (supplementary material, table S4).

Of the three combinations that met all five criteria, the Chevreul illusion in DeepFloyd IF Stage I and ADM departed from the human measurements, and Mach bands in ADM could not be compared with them; for none of them do the present results establish a reproduction of the human illusion.

\subsection{Relation to Gomez-Villa et al.}
\label{sec:4.6}

The Chevreul illusion, for which \citet{gomezvilla2025art} displayed inversion outputs of DeepFloyd IF, met all five criteria in DeepFloyd IF Stage I in the present study, whereas SBC, with which they illustrated their observation using Stable Diffusion, met none of the five criteria in SD 1.5 and SDXL and only width dependence in SD 2.1 (table~\ref{tab:D-1}). Their quantitative measure (the percentage of images that passed the threshold test; \S\ref{sec:1}), like the direction agreement rate, counts an outcome for each image and therefore does not capture what the other four criteria examine (\S\ref{sec:4.2}).

\subsection{Limitations}
\label{sec:4.7}

The present study has three limitations. First, only the decoded images were examined, and the internal activations of the networks were not. Which processing produced the changes that appeared in the images is not known, and internal representations that do not appear in the images cannot be excluded. Indeed, \citet{ranka2026denoising}, using mainly images of colour illusions, reported that in several diffusion models the activations at particular layers differ between physically identical regions, and that injecting these activations into the generation produces no measurable change in the output pixels. An analysis of decoded images, such as the present one, cannot detect internal representations of this kind. Nor can the processing behind the DoG-like change in DeepFloyd IF Stage I and ADM (\S\ref{sec:4.3}) be identified from its form alone (for example, edge enhancement would give the same form).

Second, models trained at higher resolutions (768~px for SD 2.1~\citep{stabilityai2022sd21}; around 1024~px for SDXL and PixelDiT-T~\citep{podell2024sdxl,yu2026pixeldit}; up to 1440~px for SD3.5 Medium~\citep{stabilityai2024sd35medium}; higher resolutions after 256-px pretraining for SD3 Medium~\citep{esser2024scaling}) or at an unpublished resolution (FLUX.1 [dev]) were run at 512~px for comparability (\S\ref{sec:2.2.1}), and the inversion used fixed settings ($N = 50$, the standard generation schedule of each model and effectively disabled conditioning); whether the same results would be obtained at the training resolutions or with other settings was not examined.

Third, the present study is limited to greyscale brightness illusions. Because luminance was defined as the equally weighted mean of R, G and B, all changes in chromatic directions are outside the evaluation, and the present study does not address the results for colour illusions reported by \citet{gomezvilla2025art}.

\section{Conclusions}
\label{sec:5}

Across six brightness illusions and ten diffusion models, the models whose changes agreed with the human direction during deterministic inversion varied by illusion and could not be grouped by formulation or space, and most combinations that agreed in direction did not meet one or more of the chance, width-dependence, position and form criteria, even at later inversion steps where such agreement increased. Treating agreement in direction as a reproduction of brightness illusions is therefore not supported by these measurements.

At equal image and noise coefficients, three of the 60 combinations met all five criteria: the Chevreul illusion in DeepFloyd IF Stage I and ADM, and Mach bands in ADM. These two models, trained without perceptual data, produced DoG-like changes, but at an effective scale smaller than one pixel of the 64-px image, which confines the change to luminance edges and does not account for their results for the Hermann grid, White's illusion or GI. Agreement with the DoG account is necessary but not sufficient for a reproduction of the human illusions, and the few human measurements that could be compared did not confirm a reproduction for these combinations. Identifying which of the properties shared by these two models---a pixel-space convolutional U-Net, DDIM noise prediction with a cosine schedule, or 64-px processing---produces this DoG-like change remains open.

\section*{Data accessibility}

The data are deposited in two open Zenodo records. The main record~\citep{awano2026data} (CC BY 4.0) contains the stimuli, the outputs of the DoG-family baselines, the decoded images from the inversion of six models (SD 1.5, SD 2.1, SDXL, SD3 Medium, SD3.5 Medium and ADM) and the analysis tables for all ten models. All figures and tables of this article and its supplementary material can be checked with this record alone. The second record~\citep{awano2026datanc} contains the decoded images from the inversion of the other four models (DeepFloyd IF Stage I, FLUX.1 [dev], PixelDiT-C and PixelDiT-T). Because the licences of these four models restrict commercial use, these files are distributed under the terms of each model's licence, for non-commercial research use only, with the licence texts included. Both records are open access: anyone can download all files from their DOIs without registration or a request to the author. The two records have the same file format, are described by the same README and are read by the same analysis code.

The code, with the versions of the software used, is archived on Zenodo~\citep{awano2026code} under the MIT licence and is also available on GitHub (\url{https://github.com/nawano/diffusion-inversion-brightness-illusions}). The files from the PixelDiT implementation, which are needed only to run the inversion of the two PixelDiT models and are not used by the analysis code, are in a separate folder under their original licence (NVIDIA License, NSCLv1, non-commercial use only). The weights of the ten diffusion models are available, under their own licences, from the sources listed in supplementary material, table S1, and the human brightness-matching values used for comparison were taken from \citet{blakeslee1999multiscale}.

\section*{Declaration of AI use}

The author used Claude (Anthropic) to discuss the study design and analyses, to assist in writing and debugging code, and to assist in drafting and revising the manuscript, including its English. No figure, table or numerical result was produced by the AI tool itself; all were computed by code from the data. The author made all scientific decisions on the design, analyses, interpretations and conclusions, ran the stimulus generation, inversion and analysis, checked the code, content and references, and takes full responsibility for the work.

\section*{Competing interests}

I declare I have no competing interests.

\section*{Funding}

No funding has been received for this article.

\bibliographystyle{unsrtnat}
\bibliography{references}

\end{document}


\maketitle

\noindent Section numbers (\S) and figures, tables and equations without the prefix S refer to the main text.

\tableofcontents

\begin{landscape}
\section{Models and representative steps}
\label{esm:A}

\begin{center}
\captionsetup{type=table,skip=3pt}
\caption{The ten models. FM, flow matching. Unit: processing unit (\S2.1.2 and \S2.2.2). Conditioning: the conditioning input given for the inversion (\S2.2.3). Precision: floating-point format used in the inversion; no weight quantisation was used for any model. Checkpoint: Hugging Face Hub repository (for ADM, the GitHub repository of the official implementation), with the file name where the checkpoint was downloaded separately.}
\label{tab:S1}
\scriptsize
\setlength{\tabcolsep}{2.5pt}
\renewcommand{\arraystretch}{1.0}
\begin{tabular}{@{}l l l c >{\raggedright\arraybackslash}p{20mm} l >{\raggedright\arraybackslash}p{35mm} >{\raggedright\arraybackslash}p{36mm} >{\raggedright\arraybackslash}p{53mm}@{}}
\toprule
Model & Space & Formulation & \begin{tabular}[b]{@{}c@{}}Resolution\\(px)\end{tabular} & Unit & Backbone & Conditioning & Precision & Checkpoint \\
\midrule
SD 1.5 & latent & DDIM & 512 & 8-px cell & U-Net & empty prompt & fp16 U-Net and VAE; fp32 latent state and DDIM update & \texttt{runwayml/\allowbreak stable-diffusion-v1-5}$^{a}$ \\
SD 2.1 & latent & DDIM & 512 & 8-px cell & U-Net & empty prompt & fp16 U-Net and VAE; fp32 latent state and DDIM update & \texttt{sd2-community/\allowbreak stable-diffusion-2-1}$^{b}$ \\
SDXL & latent & DDIM & 512 & 8-px cell & U-Net & empty prompt & fp16 U-Net, fp32 VAE; fp32 latent state and DDIM update & \texttt{stabilityai/\allowbreak stable-diffusion-xl-base-1.0} \\
SD3 Medium & latent & FM & 512 & 8-px cell; 16-px token & Transformer & empty prompt (CLIP-L and CLIP-G; T5 not loaded) & bf16 & \texttt{stabilityai/\allowbreak stable-diffusion-3-medium-diffusers} \\
SD3.5 Medium & latent & FM & 512 & 8-px cell; 16-px token & Transformer & empty prompt (CLIP-L and CLIP-G; T5 not loaded) & bf16 & \texttt{stabilityai/\allowbreak stable-diffusion-3.5-medium} \\
FLUX.1 [dev] & latent & FM & 512 & 8-px cell; 16-px token & Transformer & empty prompt; guidance input 1.0$^{d}$ & bf16 & \texttt{black-forest-labs/\allowbreak FLUX.1-dev} \\
PixelDiT-C & pixel & FM & 512 & 16-px patch & Transformer & null class (index 1000) & fp32 weights, bf16 autocast & \texttt{nvidia/\allowbreak PixelDiT-ImageNet}, \texttt{imagenet512\_pixeldit\_xl.ckpt} \\
PixelDiT-T & pixel & FM & 512 & 16-px patch & Transformer & empty prompt (Gemma-2-2B-it embedding) & bf16 & \texttt{nvidia/\allowbreak PixelDiT-1300M-1024px}, \texttt{pixeldit\_t2i\_v1.pth} \\
DeepFloyd IF Stage I & pixel & DDIM & 64 & conv.\ kernel & U-Net & empty prompt (T5 embedding) & fp16; fp32 DDIM update & \texttt{DeepFloyd/\allowbreak IF-I-XL-v1.0} \\
ADM (ImageNet 64) & pixel & DDIM & 64 & conv.\ kernel & U-Net & noise prediction averaged over the 1000 classes$^{c}$ & fp32 & \texttt{openai/\allowbreak guided-diffusion}, \texttt{64x64\_diffusion.pt} \\
\bottomrule
\end{tabular}

\par\smallskip
\begin{minipage}{\linewidth}
\scriptsize
$^{a}$ The official repository has been removed from the Hugging Face Hub; the commit used (451f4fe) is also in \texttt{stable-diffusion-v1-5/stable-diffusion-v1-5}, a community repository that states that it mirrors it.\par
$^{b}$ The official repository has been removed from the Hugging Face Hub; the weights were taken from a community repository that states that it mirrors it. Identity with the official weights could not be checked independently.\par
$^{c}$ For inputs to which known noise had been added, the cosine similarity between the noise predicted with the class average and that predicted with a single class was at least 0.9999, so specifying a class changes the prediction very little.\par
$^{d}$ FLUX.1 [dev] is a guidance-distilled model that takes the guidance scale as an input; it was set to 1.0, which corresponds to no classifier-free guidance.
\end{minipage}
\end{center}
\end{landscape}

\begin{table}[!ht]
\caption{Representative steps: for each target value of log-SNR, the step whose $\lambda_k$ is nearest (\S2.4.2); entry: step number ($\lambda_k$).}
\label{tab:S2}
\centering
\scriptsize
\setlength{\tabcolsep}{3pt}
\begin{tabular}{lr@{\,}rr@{\,}rr@{\,}rr@{\,}rr@{\,}rr@{\,}rr@{\,}r}
\toprule
 & \multicolumn{14}{c}{Target value of log-SNR} \\
\cmidrule(l){2-15}
Model & \multicolumn{2}{c}{$+6$} & \multicolumn{2}{c}{$+4$} & \multicolumn{2}{c}{$+2$} & \multicolumn{2}{c}{$0$} & \multicolumn{2}{c}{$-2$} & \multicolumn{2}{c}{$-4$} & \multicolumn{2}{c}{$-6$} \\
\midrule
SD 1.5 & 1 & \phantom{$-$}(6.37) & 2 & \phantom{$-$}(3.91) & 6 & \phantom{$-$}(2.12) & 19 & ($-$0.05) & 33 & ($-$1.95) & 45 & ($-$4.05) & 50 & ($-$5.15) \\
SD 2.1 & 1 & \phantom{$-$}(6.37) & 2 & \phantom{$-$}(3.91) & 6 & \phantom{$-$}(2.12) & 19 & ($-$0.05) & 33 & ($-$1.95) & 45 & ($-$4.05) & 50 & ($-$5.15) \\
SDXL & 1 & \phantom{$-$}(6.37) & 2 & \phantom{$-$}(3.91) & 6 & \phantom{$-$}(2.12) & 19 & ($-$0.05) & 33 & ($-$1.95) & 45 & ($-$4.05) & 50 & ($-$5.15) \\
SD3 Medium & 2 & \phantom{$-$}(5.27) & 3 & \phantom{$-$}(3.97) & 6 & \phantom{$-$}(2.09) & 13 & \phantom{$-$}(0.03) & 24 & ($-$1.96) & 36 & ($-$4.04) & 44 & ($-$6.14) \\
SD3.5 Medium & 2 & \phantom{$-$}(5.27) & 3 & \phantom{$-$}(3.97) & 6 & \phantom{$-$}(2.09) & 13 & \phantom{$-$}(0.03) & 24 & ($-$1.96) & 36 & ($-$4.04) & 44 & ($-$6.14) \\
FLUX.1 [dev] & 2 & \phantom{$-$}(6.39) & 4 & \phantom{$-$}(4.17) & 9 & \phantom{$-$}(2.00) & 18 & ($-$0.00) & 30 & ($-$2.01) & 40 & ($-$3.98) & 46 & ($-$6.10) \\
PixelDiT-C & 1 & \phantom{$-$}(5.59) & 2 & \phantom{$-$}(4.16) & 5 & \phantom{$-$}(2.20) & 13 & ($-$0.11) & 24 & ($-$2.04) & 36 & ($-$4.09) & 43 & ($-$5.83) \\
PixelDiT-T & 1 & \phantom{$-$}(5.59) & 2 & \phantom{$-$}(4.16) & 5 & \phantom{$-$}(2.20) & 13 & ($-$0.11) & 24 & ($-$2.04) & 36 & ($-$4.09) & 43 & ($-$5.83) \\
DeepFloyd IF Stage I & 2 & \phantom{$-$}(6.27) & 5 & \phantom{$-$}(3.95) & 12 & \phantom{$-$}(1.97) & 26 & ($-$0.03) & 40 & ($-$2.07) & 47 & ($-$4.18) & 49 & ($-$5.60) \\
ADM (ImageNet 64) & 2 & \phantom{$-$}(6.27) & 5 & \phantom{$-$}(3.95) & 12 & \phantom{$-$}(1.97) & 26 & ($-$0.03) & 40 & ($-$2.07) & 47 & ($-$4.18) & 49 & ($-$5.60) \\
\bottomrule
\end{tabular}

\par\smallskip
\begin{minipage}{\linewidth}
\footnotesize
Note. For the DDIM models, the update at $k = 0$ (equation~(3)) uses the schedule value $\bar{\alpha}_0$, which is slightly less than 1, whereas the state at $k = 0$ is assigned $\lambda = +\infty$ for the alignment (\S2.4.1). For DeepFloyd IF Stage I and ADM, $t_1 = t_0 = 0$, so the first update does not change the state.
\end{minipage}
\end{table}

\clearpage
\begin{landscape}
\section{\texorpdfstring{$S$ at the VAE stage}{S at the VAE stage}}
\label{esm:B}

\begin{center}
\captionsetup{type=table}
\caption{$S$ produced by VAE encoding and decoding alone ($L_0 - x_0$, before the first inversion step, with the windows and formulae of \S2.5.2) in the latent-space models, 512-px stimuli. First row of each model: mean over the three contrasts $\times$ four replicates; second row: [minimum, maximum]. The first five columns are the below-cell conditions (primary variable 4~px); Chev $w = 8$ is the Chevreul illusion at a step width of 8~px (discussed in \S3.3.1); the last column gives, among all other conditions, the largest absolute mean and its condition. Values for every condition are in the public data. Illusion abbreviations as in table~1.}
\label{tab:S3}
\scriptsize
\setlength{\tabcolsep}{4pt}
\begin{tabular}{lccccccc}
\toprule
Model & Mach $w = 4$ & Chev $w = 4$ & Herm $w = 4$ & SBC $a = 4$ & White $w = 4$ & Chev $w = 8$ & \begin{tabular}[b]{@{}c@{}}Other conditions:\\largest $|\mathrm{mean}|$\end{tabular} \\
\midrule
SD 1.5 & $-$0.003 & $-$0.105 & $-$0.041 & $-$0.035 & 0.197 & $-$0.067 & $-$0.016 \\
 & [$-$0.019, \phantom{$-$}0.012] & [$-$0.134, $-$0.067] & [$-$0.074, $-$0.001] & [$-$0.134, \phantom{$-$}0.197] & \phantom{$-$}[0.085, \phantom{$-$}0.318] & [$-$0.092, $-$0.039] & (SBC, $a = 16$) \\[2pt]
SD 2.1 & $-$0.006 & $-$0.103 & $-$0.025 & $-$0.014 & 0.145 & $-$0.064 & \phantom{$-$}0.040 \\
 & [$-$0.020, \phantom{$-$}0.010] & [$-$0.145, $-$0.064] & [$-$0.053, \phantom{$-$}0.018] & [$-$0.076, \phantom{$-$}0.027] & \phantom{$-$}[0.073, \phantom{$-$}0.328] & [$-$0.112, $-$0.033] & (White, $w = 8$) \\[2pt]
SDXL & \phantom{$-$}0.001 & $-$0.040 & $-$0.033 & $-$0.016 & 0.385 & $-$0.022 & \phantom{$-$}0.030 \\
 & [$-$0.001, \phantom{$-$}0.004] & [$-$0.107, $-$0.006] & [$-$0.051, $-$0.017] & [$-$0.086, \phantom{$-$}0.060] & \phantom{$-$}[0.197, \phantom{$-$}0.642] & [$-$0.029, $-$0.013] & (White, $w = 8$) \\[2pt]
SD3 Medium & $-$0.004 & $-$0.014 & $-$0.020 & $-$0.033 & 0.510 & $-$0.010 & $-$0.027 \\
 & [$-$0.009, $-$0.001] & [$-$0.019, $-$0.007] & [$-$0.028, $-$0.011] & [$-$0.049, $-$0.015] & \phantom{$-$}[0.284, \phantom{$-$}0.759] & [$-$0.013, $-$0.005] & (SBC, $a = 8$) \\[2pt]
SD3.5 Medium & $-$0.004 & $-$0.013 & $-$0.020 & $-$0.031 & 0.511 & $-$0.009 & $-$0.026 \\
 & [$-$0.008, $-$0.001] & [$-$0.019, $-$0.006] & [$-$0.030, $-$0.011] & [$-$0.048, $-$0.017] & \phantom{$-$}[0.284, \phantom{$-$}0.762] & [$-$0.013, $-$0.003] & (SBC, $a = 8$) \\[2pt]
FLUX.1 [dev] & $-$0.002 & $-$0.009 & $-$0.004 & $-$0.014 & 0.288 & $-$0.007 & $-$0.010 \\
 & [$-$0.003, \phantom{$-$}0.000] & [$-$0.030, \phantom{$-$}0.005] & [$-$0.010, \phantom{$-$}0.001] & [$-$0.040, \phantom{$-$}0.004] & \phantom{$-$}[0.097, \phantom{$-$}0.686] & [$-$0.015, $-$0.000] & (SBC, $a = 8$) \\
\bottomrule
\end{tabular}

\end{center}
\end{landscape}

\clearpage
\section{Comparison with the magnitude of human illusions}
\label{esm:C}

The human values in table~\ref{tab:S4} are those of the two observers (MM and BB) of \citet{blakeslee1999multiscale}, read from figure~5 of that study, which gives the matches as proportions of the mean luminance (50~cd/m$^2$, 0.5 in the present units); they were multiplied by 0.5 for all three illusions. For SBC and White's illusion, the human value is the difference between the luminances matched to the two test patches. For GI, it is the amplitude of the grating induced in the test field: half the difference between the luminances matched at the peak and at the trough of the inducing grating, divided by 0.974 to correct for the attenuation caused by matching over a 1$^\circ$ extent (averaging a sinusoid over 1$^\circ$ of an 8$^\circ$ period multiplies its amplitude by 0.974).

Of the dimensions other than the primary variable, the test-field height of GI matches the 1$^\circ$ height of the human measurements only at 32~px/deg (so GI is compared at 32~px/deg only in table~\ref{tab:S4}), whereas the dimensions of SBC and White's illusion do not match those of the stimuli in the human measurements. At 32~px/deg, the width of the SBC half-field corresponds to 8$^\circ$ (about 17$^\circ$ in the stimuli of that study), and the height of the patches of White's illusion corresponds to 4$^\circ$ (twice the stripe width in those stimuli).

To evaluate $S$ at the stimulus sizes of the human measurements (table~\ref{tab:S4}), levels of the 64-px stimuli were expressed in 512-px-equivalent pixels (\S2.1.2); when a converted size fell between two levels of the primary variable, $S$ was interpolated linearly against the logarithm of the primary variable, because the levels are spaced in factors of two. In \S3.3.2, where $|d'| > 2$ is checked for the 1$^\circ$/3$^\circ$ SBC ratio at 32~px/deg, 3$^\circ$ (96~px) lies between the two largest levels of $a$, and because $d'$ is not defined at the largest level (\S2.5.2), $|d'| > 2$ was checked at the smaller one (64~px, or 8~px in the 64-px stimuli).

\begin{table}[!ht]
\caption{$S$ at the stimulus sizes of the human measurements (\S2.5.2), at the representative step nearest log-SNR = 0 and $c = 1.00$ (mean over three shifts and one mirrored image), with pixels converted to visual angle at 16, 32 and 64~px/deg (rows). The main text uses 32~px/deg. SBC 1$^\circ$ and 3$^\circ$: patch size; White 1$^\circ$ and 2$^\circ$: stripe width; GI 1$^\circ$: test-field height 1$^\circ$ with an 8$^\circ$ period, compared at 32~px/deg only. ---: outside the range of levels; for the ratio, also where either value is not positive. Bold: above the larger of the two observers' values. ODOG: the same ratio for the output of ODOG (512-px stimuli; the output is not in luminance units, so only the ratio is given). Human: observers MM and BB (see text). Illusion abbreviations as in table~1.}
\label{tab:S4}
\centering
\scriptsize
\setlength{\tabcolsep}{4pt}
\renewcommand{\arraystretch}{0.9}
\begin{tabular}{lccccccc}
\toprule
 & & \multicolumn{3}{c}{SBC} & \multicolumn{2}{c}{White} & GI \\
\cmidrule(lr){3-5} \cmidrule(lr){6-7} \cmidrule(l){8-8}
Model & px/deg & 1$^\circ$ & 3$^\circ$ & 1$^\circ$/3$^\circ$ & 1$^\circ$ & 2$^\circ$ & 1$^\circ$ \\
\midrule
SD 1.5 & 16 & $-$0.029 & $-$0.006 & --- & \phantom{$-$}\phantom{0.}\llap{\textbf{0.}}\rlap{\textbf{068}}\phantom{068} & $-$0.002 & --- \\
 & 32 & $-$0.020 & $-$0.001 & --- & $-$0.002 & \phantom{$-$}0.002 & \phantom{$-$}0.014 \\
 & 64 & \phantom{$-$}0.004 & --- & --- & \phantom{$-$}0.002 & --- & --- \\
SD 2.1 & 16 & \phantom{$-$}0.044 & \phantom{$-$}0.016 & 2.8\phantom{0} & \phantom{$-$}\phantom{0.}\llap{\textbf{0.}}\rlap{\textbf{062}}\phantom{062} & \phantom{$-$}0.021 & --- \\
 & 32 & \phantom{$-$}0.026 & \phantom{$-$}0.006 & 4.2\phantom{0} & \phantom{$-$}0.021 & \phantom{$-$}0.023 & \phantom{$-$}0.028 \\
 & 64 & \phantom{$-$}0.009 & --- & --- & \phantom{$-$}0.023 & --- & --- \\
SDXL & 16 & \phantom{$-$}0.076 & $-$0.002 & --- & $-$0.017 & \phantom{$-$}0.004 & --- \\
 & 32 & $-$0.005 & \phantom{$-$}0.003 & --- & \phantom{$-$}0.004 & \phantom{$-$}0.003 & $-$0.001 \\
 & 64 & \phantom{$-$}0.001 & --- & --- & \phantom{$-$}0.003 & --- & --- \\
SD3 Medium & 16 & \phantom{$-$}0.075 & \phantom{$-$}0.010 & 7.6\phantom{0} & \phantom{$-$}0.020 & \phantom{$-$}0.014 & --- \\
 & 32 & \phantom{$-$}0.016 & \phantom{$-$}0.004 & 4.3\phantom{0} & \phantom{$-$}0.014 & \phantom{$-$}0.007 & \phantom{$-$}0.002 \\
 & 64 & \phantom{$-$}0.006 & --- & --- & \phantom{$-$}0.007 & --- & --- \\
SD3.5 Medium & 16 & \phantom{$-$}0.023 & \phantom{$-$}0.002 & 9.9\phantom{0} & \phantom{$-$}\phantom{0.}\llap{\textbf{0.}}\rlap{\textbf{061}}\phantom{061} & \phantom{$-$}0.018 & --- \\
 & 32 & \phantom{$-$}0.002 & \phantom{$-$}0.002 & 1.2\phantom{0} & \phantom{$-$}0.018 & $-$0.000 & \phantom{$-$}0.003 \\
 & 64 & \phantom{$-$}0.002 & --- & --- & $-$0.000 & --- & --- \\
FLUX.1 [dev] & 16 & \phantom{$-$}0.031 & \phantom{$-$}0.009 & 3.4\phantom{0} & \phantom{$-$}0.017 & \phantom{$-$}0.008 & --- \\
 & 32 & \phantom{$-$}0.017 & $-$0.000 & --- & \phantom{$-$}0.008 & \phantom{$-$}0.001 & \phantom{$-$}0.008 \\
 & 64 & \phantom{$-$}0.004 & --- & --- & \phantom{$-$}0.001 & --- & --- \\
PixelDiT-C & 16 & \phantom{$-$}\phantom{0.}\llap{\textbf{0.}}\rlap{\textbf{373}}\phantom{373} & \phantom{$-$}0.113 & 3.3\phantom{0} & $-$0.078 & $-$0.049 & --- \\
 & 32 & \phantom{$-$}0.161 & \phantom{$-$}0.057 & 2.8\phantom{0} & $-$0.049 & $-$0.012 & $-$0.030 \\
 & 64 & \phantom{$-$}0.079 & --- & --- & $-$0.012 & --- & --- \\
PixelDiT-T & 16 & \phantom{$-$}0.026 & \phantom{$-$}0.010 & 2.6\phantom{0} & $-$0.009 & \phantom{$-$}0.001 & --- \\
 & 32 & \phantom{$-$}0.013 & \phantom{$-$}0.007 & 1.9\phantom{0} & \phantom{$-$}0.001 & \phantom{$-$}0.003 & \phantom{$-$}0.001 \\
 & 64 & \phantom{$-$}0.008 & --- & --- & \phantom{$-$}0.003 & --- & --- \\
DeepFloyd IF Stage I & 16 & \phantom{$-$}\phantom{0.}\llap{\textbf{0.}}\rlap{\textbf{491}}\phantom{491} & \phantom{$-$}0.078 & 6.3\phantom{0} & \phantom{$-$}0.030 & \phantom{$-$}0.026 & --- \\
 & 32 & \phantom{$-$}0.123 & \phantom{$-$}0.031 & 3.9\phantom{0} & \phantom{$-$}0.026 & \phantom{$-$}0.008 & $-$0.041 \\
 & 64 & \phantom{$-$}0.046 & --- & --- & \phantom{$-$}0.008 & --- & --- \\
ADM (ImageNet 64) & 16 & \phantom{$-$}\phantom{0.}\llap{\textbf{0.}}\rlap{\textbf{512}}\phantom{512} & \phantom{$-$}0.062 & 8.3\phantom{0} & \phantom{$-$}\phantom{0.}\llap{\textbf{0.}}\rlap{\textbf{061}}\phantom{061} & \phantom{$-$}0.010 & --- \\
 & 32 & \phantom{$-$}0.118 & \phantom{$-$}0.016 & 7.4\phantom{0} & \phantom{$-$}0.010 & $-$0.000 & $-$0.031 \\
 & 64 & \phantom{$-$}0.023 & --- & --- & $-$0.000 & --- & --- \\[2pt]
ODOG & 16 &  &  & 1.9\phantom{0} &  &  &  \\
 & 32 &  &  & 1.8\phantom{0} &  &  &  \\
 & 64 &  &  & --- &  &  &  \\[2pt]
Human (MM) &  & \phantom{$-$}0.181 & \phantom{$-$}0.113 & 1.60 & \phantom{$-$}0.042 & \phantom{$-$}0.036 & \phantom{$-$}0.036 \\
Human (BB) &  & \phantom{$-$}0.216 & \phantom{$-$}0.125 & 1.72 & \phantom{$-$}0.051 & \phantom{$-$}0.051 & \phantom{$-$}0.028 \\
\bottomrule
\end{tabular}

\end{table}

\clearpage
\section{Supplementary results for the waveform correlation}
\label{esm:D}

\subsection{\texorpdfstring{Sensitivity to the threshold on $r_{\max}$}{Sensitivity to the threshold on r max}}
\label{esm:D.1}

Table~\ref{tab:S5} gives the results when the threshold on $r_{\max}$ for reporting $\sigma_{\mathrm{eff}}$ (\S2.5.3) is changed to 0.4 and 0.6. The values of $\sigma_{\mathrm{eff}}$ described in \S3.4 for the Chevreul illusion and GI in DeepFloyd IF Stage I and ADM and for Mach bands in ADM (the lower end of the $\sigma_c$ range) were the same at every threshold. When the threshold on $r_{\max}$ in the form criterion (\S2.8) was changed to 0.4 or 0.6, the three combinations that met all five criteria at $\lambda = 0$ met all five criteria at both thresholds; at 0.4, SBC in DeepFloyd IF Stage I and ADM also met all five criteria.

\begin{table}[!ht]
\caption{Sensitivity of the effective scale to the threshold on $r_{\max}$, at the representative step nearest log-SNR = 0. For each threshold (rows), each entry gives the percentage of stimuli with $r_{\max}$ at or above the threshold and, in parentheses, the median $\sigma_{\mathrm{eff}}$ (px; 512-px-equivalent pixels for the 64-px models, \S2.6) over those stimuli, given only where the percentage is at least 50\% (the rule of figure~5b). Percentages are pooled across all three contrasts, whereas the form criterion (\S2.8) requires at least 50\% at each contrast separately. $\le$1 and $\ge$64: the median is at an end of the $\sigma_c$ range. Same stimuli as figure~5. Illusion abbreviations as in table~1.}
\label{tab:S5}
\centering
\scriptsize
\setlength{\tabcolsep}{3pt}
\begin{tabular}{lc@{\hspace{12pt}}r@{\,}lr@{\,}lr@{\,}lr@{\,}lr@{\,}lr@{\,}l}
\toprule
Model & Threshold & \multicolumn{2}{c}{Mach} & \multicolumn{2}{c}{Chev} & \multicolumn{2}{c}{Herm} & \multicolumn{2}{c}{SBC} & \multicolumn{2}{c}{White} & \multicolumn{2}{c}{GI} \\
\midrule
SD 1.5 & 0.4 & 50\% & (7) & 67\% & (8) & 6\% &  & 0\% &  & 10\% &  & 0\% &  \\
 & 0.5 & 30\% &  & 50\% & (16) & 0\% &  & 0\% &  & 4\% &  & 0\% &  \\
 & 0.6 & 22\% &  & 29\% &  & 0\% &  & 0\% &  & 0\% &  & 0\% &  \\[2pt]
SD 2.1 & 0.4 & 93\% & (6) & 65\% & (6) & 10\% &  & 0\% &  & 0\% &  & 11\% &  \\
 & 0.5 & 70\% & (5) & 46\% &  & 0\% &  & 0\% &  & 0\% &  & 0\% &  \\
 & 0.6 & 63\% & (5) & 31\% &  & 0\% &  & 0\% &  & 0\% &  & 0\% &  \\[2pt]
SDXL & 0.4 & 53\% & (7) & 65\% & (28) & 4\% &  & 3\% &  & 19\% &  & 6\% &  \\
 & 0.5 & 42\% &  & 38\% &  & 2\% &  & 2\% &  & 12\% &  & 1\% &  \\
 & 0.6 & 37\% &  & 19\% &  & 0\% &  & 0\% &  & 6\% &  & 0\% &  \\[2pt]
SD3 Medium & 0.4 & 28\% &  & 62\% & ($\ge$64) & 19\% &  & 15\% &  & 29\% &  & 0\% &  \\
 & 0.5 & 18\% &  & 38\% &  & 0\% &  & 3\% &  & 10\% &  & 0\% &  \\
 & 0.6 & 3\% &  & 25\% &  & 0\% &  & 0\% &  & 8\% &  & 0\% &  \\[2pt]
SD3.5 Medium & 0.4 & 48\% &  & 60\% & ($\ge$64) & 8\% &  & 8\% &  & 42\% &  & 0\% &  \\
 & 0.5 & 32\% &  & 46\% &  & 0\% &  & 3\% &  & 12\% &  & 0\% &  \\
 & 0.6 & 18\% &  & 40\% &  & 0\% &  & 0\% &  & 2\% &  & 0\% &  \\[2pt]
FLUX.1 [dev] & 0.4 & 63\% & (3) & 23\% &  & 15\% &  & 3\% &  & 25\% &  & 11\% &  \\
 & 0.5 & 40\% &  & 6\% &  & 0\% &  & 0\% &  & 4\% &  & 3\% &  \\
 & 0.6 & 22\% &  & 0\% &  & 0\% &  & 0\% &  & 0\% &  & 0\% &  \\[2pt]
PixelDiT-C & 0.4 & 14\% &  & 10\% &  & 0\% &  & 0\% &  & 0\% &  & 0\% &  \\
 & 0.5 & 3\% &  & 10\% &  & 0\% &  & 0\% &  & 0\% &  & 0\% &  \\
 & 0.6 & 0\% &  & 0\% &  & 0\% &  & 0\% &  & 0\% &  & 0\% &  \\[2pt]
PixelDiT-T & 0.4 & 8\% &  & 18\% &  & 0\% &  & 1\% &  & 0\% &  & 0\% &  \\
 & 0.5 & 0\% &  & 15\% &  & 0\% &  & 0\% &  & 0\% &  & 0\% &  \\
 & 0.6 & 0\% &  & 8\% &  & 0\% &  & 0\% &  & 0\% &  & 0\% &  \\[2pt]
DeepFloyd IF Stage I & 0.4 & 63\% & (8) & 100\% & ($\le$1) & 58\% & ($\le$1) & 81\% & ($\le$1) & 36\% &  & 100\% & ($\le$1) \\
 & 0.5 & 53\% & (9) & 100\% & ($\le$1) & 44\% &  & 56\% & (2) & 33\% &  & 92\% & ($\le$1) \\
 & 0.6 & 38\% &  & 86\% & ($\le$1) & 44\% &  & 46\% &  & 22\% &  & 54\% & ($\le$1) \\[2pt]
ADM (ImageNet 64) & 0.4 & 98\% & ($\le$1) & 100\% & ($\le$1) & 33\% &  & 79\% & (1) & 0\% &  & 100\% & ($\le$1) \\
 & 0.5 & 97\% & ($\le$1) & 100\% & ($\le$1) & 8\% &  & 56\% & (2) & 0\% &  & 100\% & ($\le$1) \\
 & 0.6 & 95\% & ($\le$1) & 100\% & ($\le$1) & 3\% &  & 42\% &  & 0\% &  & 58\% & ($\le$1) \\
\bottomrule
\end{tabular}

\end{table}

\clearpage
\subsection{Correlation with the published multiscale models}
\label{esm:D.2}

Table~\ref{tab:S6} gives $r_{K1}$ between the residual change $\Delta_k^{\perp}$ and the outputs of the published models (ODOG, LODOG and FLODOG). The largest of the three values exceeded $r_{\max}$ in figure~5a only for the Hermann grid in the six latent-space models (by 0.03 to 0.24) and for GI in FLUX.1 [dev] and White's illusion in ADM (by 0.01 and 0.03); in the other combinations it did not exceed $r_{\max}$. However, because $r_{\max}$ is the maximum over seven $\sigma_c$ values selected separately for each stimulus, it tends to be higher than the correlation with a published model whose filters are fixed.

\begin{table}[!ht]
\caption{Median waveform correlation $r_{K1}$ between the residual change $\Delta_k^{\perp}$ and the outputs of ODOG, LODOG and FLODOG (32~px/deg; rows) at the representative step nearest log-SNR = 0. Same stimuli as figure~5 (below-cell and narrow-ramp conditions excluded; \S2.5.2). Compare with $r_{\max}$ in figure~5a. Illusion abbreviations as in table~1.}
\label{tab:S6}
\centering
\scriptsize
\setlength{\tabcolsep}{4pt}
\begin{tabular}{l@{\hspace{12pt}}l@{\hspace{12pt}}cccccc}
\toprule
Model & Compared with & Mach & Chev & Herm & SBC & White & GI \\
\midrule
SD 1.5 & ODOG & \phantom{$-$}0.15 & \phantom{$-$}0.36 & \phantom{$-$}0.29 & \phantom{$-$}0.01 & \phantom{$-$}0.12 & \phantom{$-$}0.09 \\
 & LODOG & \phantom{$-$}0.17 & \phantom{$-$}0.38 & \phantom{$-$}0.34 & \phantom{$-$}0.00 & \phantom{$-$}0.14 & \phantom{$-$}0.11 \\
 & FLODOG & \phantom{$-$}0.19 & \phantom{$-$}0.33 & \phantom{$-$}0.30 & \phantom{$-$}0.03 & \phantom{$-$}0.16 & \phantom{$-$}0.08 \\[2pt]
SD 2.1 & ODOG & \phantom{$-$}0.29 & \phantom{$-$}0.38 & \phantom{$-$}0.27 & \phantom{$-$}0.06 & \phantom{$-$}0.11 & \phantom{$-$}0.21 \\
 & LODOG & \phantom{$-$}0.35 & \phantom{$-$}0.38 & \phantom{$-$}0.31 & \phantom{$-$}0.04 & \phantom{$-$}0.13 & \phantom{$-$}0.20 \\
 & FLODOG & \phantom{$-$}0.36 & \phantom{$-$}0.37 & \phantom{$-$}0.27 & \phantom{$-$}0.06 & \phantom{$-$}0.07 & \phantom{$-$}0.09 \\[2pt]
SDXL & ODOG & \phantom{$-$}0.16 & \phantom{$-$}0.11 & \phantom{$-$}0.28 & \phantom{$-$}0.07 & \phantom{$-$}0.16 & \phantom{$-$}0.11 \\
 & LODOG & \phantom{$-$}0.18 & \phantom{$-$}0.14 & \phantom{$-$}0.30 & \phantom{$-$}0.05 & \phantom{$-$}0.20 & \phantom{$-$}0.11 \\
 & FLODOG & \phantom{$-$}0.24 & $-$0.01 & \phantom{$-$}0.29 & \phantom{$-$}0.04 & \phantom{$-$}0.13 & \phantom{$-$}0.08 \\[2pt]
SD3 Medium & ODOG & $-$0.23 & $-$0.27 & \phantom{$-$}0.31 & $-$0.06 & \phantom{$-$}0.20 & \phantom{$-$}0.08 \\
 & LODOG & $-$0.24 & $-$0.29 & \phantom{$-$}0.36 & $-$0.03 & \phantom{$-$}0.24 & \phantom{$-$}0.07 \\
 & FLODOG & $-$0.23 & $-$0.35 & \phantom{$-$}0.32 & $-$0.07 & \phantom{$-$}0.17 & \phantom{$-$}0.02 \\[2pt]
SD3.5 Medium & ODOG & \phantom{$-$}0.11 & $-$0.08 & \phantom{$-$}0.28 & $-$0.03 & \phantom{$-$}0.26 & \phantom{$-$}0.05 \\
 & LODOG & \phantom{$-$}0.08 & $-$0.05 & \phantom{$-$}0.33 & $-$0.05 & \phantom{$-$}0.29 & \phantom{$-$}0.05 \\
 & FLODOG & \phantom{$-$}0.11 & $-$0.24 & \phantom{$-$}0.35 & $-$0.06 & \phantom{$-$}0.26 & \phantom{$-$}0.04 \\[2pt]
FLUX.1 [dev] & ODOG & \phantom{$-$}0.04 & \phantom{$-$}0.16 & \phantom{$-$}0.54 & \phantom{$-$}0.07 & \phantom{$-$}0.23 & \phantom{$-$}0.24 \\
 & LODOG & \phantom{$-$}0.07 & \phantom{$-$}0.20 & \phantom{$-$}0.53 & \phantom{$-$}0.08 & \phantom{$-$}0.29 & \phantom{$-$}0.26 \\
 & FLODOG & \phantom{$-$}0.14 & \phantom{$-$}0.05 & \phantom{$-$}0.39 & \phantom{$-$}0.04 & \phantom{$-$}0.21 & \phantom{$-$}0.16 \\[2pt]
PixelDiT-C & ODOG & \phantom{$-$}0.07 & $-$0.03 & $-$0.77 & $-$0.02 & $-$0.25 & $-$0.06 \\
 & LODOG & \phantom{$-$}0.07 & $-$0.08 & $-$0.74 & $-$0.01 & $-$0.35 & $-$0.13 \\
 & FLODOG & \phantom{$-$}0.08 & \phantom{$-$}0.00 & $-$0.52 & $-$0.04 & $-$0.23 & $-$0.22 \\[2pt]
PixelDiT-T & ODOG & \phantom{$-$}0.13 & \phantom{$-$}0.10 & $-$0.06 & \phantom{$-$}0.02 & \phantom{$-$}0.00 & \phantom{$-$}0.02 \\
 & LODOG & \phantom{$-$}0.13 & \phantom{$-$}0.11 & $-$0.04 & \phantom{$-$}0.02 & $-$0.02 & \phantom{$-$}0.00 \\
 & FLODOG & \phantom{$-$}0.15 & \phantom{$-$}0.15 & $-$0.02 & \phantom{$-$}0.02 & \phantom{$-$}0.01 & $-$0.05 \\[2pt]
DeepFloyd IF Stage I & ODOG & \phantom{$-$}0.01 & \phantom{$-$}0.41 & $-$0.05 & \phantom{$-$}0.31 & \phantom{$-$}0.05 & \phantom{$-$}0.27 \\
 & LODOG & \phantom{$-$}0.04 & \phantom{$-$}0.43 & \phantom{$-$}0.00 & \phantom{$-$}0.27 & \phantom{$-$}0.05 & \phantom{$-$}0.25 \\
 & FLODOG & \phantom{$-$}0.10 & \phantom{$-$}0.52 & \phantom{$-$}0.06 & \phantom{$-$}0.20 & \phantom{$-$}0.09 & \phantom{$-$}0.15 \\[2pt]
ADM (ImageNet 64) & ODOG & \phantom{$-$}0.30 & \phantom{$-$}0.49 & \phantom{$-$}0.06 & \phantom{$-$}0.20 & \phantom{$-$}0.25 & \phantom{$-$}0.29 \\
 & LODOG & \phantom{$-$}0.36 & \phantom{$-$}0.54 & \phantom{$-$}0.12 & \phantom{$-$}0.18 & \phantom{$-$}0.27 & \phantom{$-$}0.28 \\
 & FLODOG & \phantom{$-$}0.46 & \phantom{$-$}0.70 & $-$0.02 & \phantom{$-$}0.17 & \phantom{$-$}0.02 & \phantom{$-$}0.14 \\
\bottomrule
\end{tabular}

\end{table}

\clearpage
\section{Direction agreement at seven target points}
\label{esm:E}

\begin{figure}[!ht]
\centering
\includegraphics{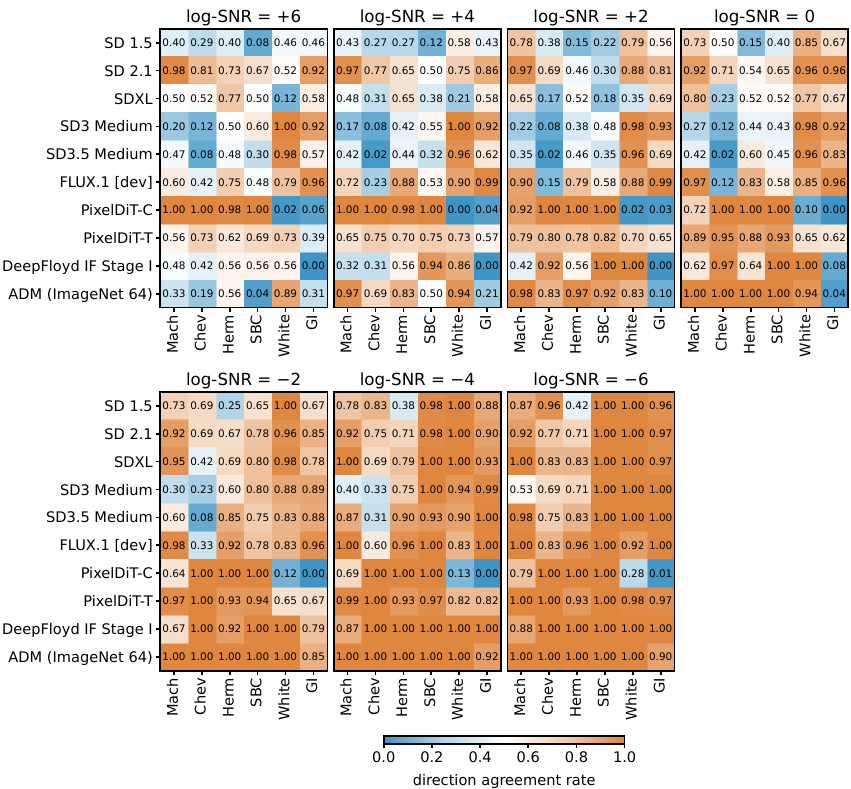}
\caption{Direction agreement rate at seven target values of log-SNR: fraction of stimuli with $S$ in the human direction for each model (rows) and illusion (columns) at the representative steps nearest log-SNR = $+6$, $+4$, $+2$, $0$, $-2$, $-4$ and $-6$ (panels; steps in table~\ref{tab:S2}). Figure~3 shows the panels $+4$ to $-2$. Stimuli, exclusions and colour scale as in figure~3. Illusion abbreviations as in table~1.}
\label{fig:S1}
\end{figure}

\clearpage
\section{Decoded images}
\label{esm:F}

\begin{figure}[!ht]
\centering
\includegraphics{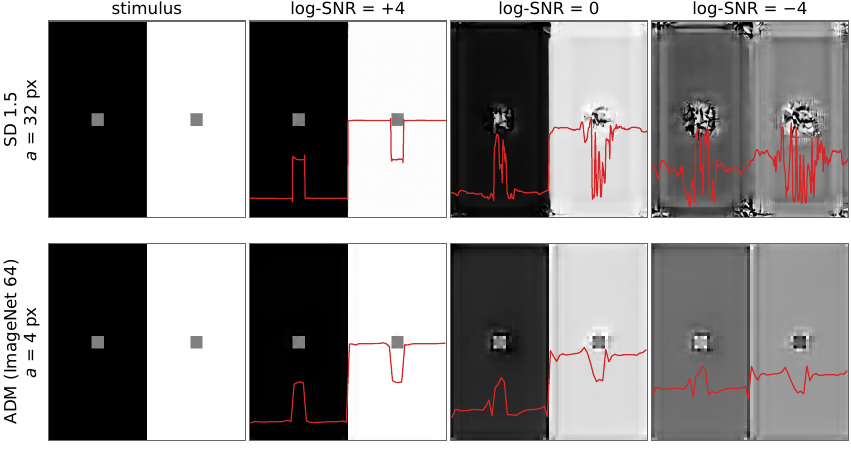}
\caption{Decoded images for SBC at $c = 1.00$: SD 1.5 ($a = 32$~px, top row) and ADM ($a = 4$~px, bottom row); in both, the patch size is 1/16 of the image width. Stimulus and decoded image $L_k$ at the representative steps nearest log-SNR = $+4$, $0$ and $-4$, on a fixed grey scale (0--1). Red: luminance along the row through the patch centres, on the same vertical scale in every panel (luminance 0 at 90\% and 1 at 50\% of the panel height from the top). The luminance difference between the two half-fields, measured in an $a \times a$ window in the same columns as each patch with its lower edge $2a$ above the patch, is 0.99, 0.82 and 0.20 times that of the stimulus for SD 1.5 and 0.99, 0.71 and 0.18 times for ADM at log-SNR = $+4$, $0$ and $-4$.}
\label{fig:S2}
\end{figure}

\clearpage
\section{Supplementary details of the methods}
\label{esm:G}

\subsection{Construction of the stimuli}
\label{esm:G.1}

\paragraph{Mach bands.} A ramp of width $w$ has $w$ equally spaced intermediate values that do not include the plateau values (except that, for $c = 0.50$ and $w = 128$~px, the column at each end has the same value as the plateau because of rounding to 8 bits).

\paragraph{Chevreul illusion.} The values of the five steps divide the range from $L_{\mathrm{dark}}$ to $L_{\mathrm{light}}$ in equation~(1) into equal intervals and are rounded: 0, 64, 128, 191 and 255 at $c = 1.00$; 32, 80, 128, 175 and 223 at $c = 0.75$; and 64, 96, 128, 159 and 191 at $c = 0.50$.

\paragraph{Hermann grid.} The side of the inner square is 120~px at 512~px and 12~px (rather than 15~px, 1/8 of 120~px) in the 64-px stimuli. At the widest corridor width (64~px at 512~px and 8~px in the 64-px stimuli), the side of the inner square is less than twice the corridor width (ratios of 1.875 and 1.5), so the surround of a DoG matched to the corridor width reaches the neighbouring corridor and can reduce the difference between intersections and corridors. This level was kept because the DoG-family baselines are subject to the same effect and the scale at which the models respond is not known in advance.

\paragraph{White's illusion.} The two patches are placed symmetrically about the vertical midline of the image, with their centres separated by the largest odd multiple of $w$ not exceeding half the image width, so that they lie on stripes of opposite polarity.

\subsection{\texorpdfstring{Pseudo-$S$ and the indicative threshold for $d'$}{Pseudo-S and the indicative threshold for d'}}
\label{esm:G.2}

The pseudo-$S$ (\S2.5.2) is the difference between one control tile in the dark region and one in the light region for Mach bands, SBC and White's illusion; the mean of the fitted end-to-end differences (slope multiplied by $(w - 1)$) of three adjacent control tiles in one of the two outer steps for the Chevreul illusion; and, for the Hermann grid, the difference between the mean of four control tiles on the corridors and that of eight other control tiles (for GI, see \S2.5.2). The placement of the control tiles and the computation of $\sigma_{\mathrm{ctrl}}$ for each illusion are specified in the public code~\citep{awano2026code}. $d'$ is not defined when the standard deviation of the pixel values of $\Delta_k$ within the control tiles is below about $10^{-3}$, twice the float16 quantisation interval for luminances of 0.5--1.0 (the luminance of the decoded images was stored in float16 for all models), or at the largest level of the primary variable for the Chevreul illusion, the Hermann grid, SBC and White's illusion, where the control tiles cannot be placed.

Whether the indicative threshold $|d'| > 2$ (\S2.5.2) is appropriate was checked by computing $d'$ with the window arrangement of each illusion for images of noise of the same size as each stimulus, containing no illusion signal (normally distributed noise, independent at each pixel), in place of $\Delta_k$ (500 images per condition). The proportion with $|d'| > 2$ was 0.13 or less except in the conditions with the fewest control tiles (the second-largest level of the primary variable for the Chevreul illusion and White's illusion), where it was 0.19--0.21. This is because $\sigma_{\mathrm{ctrl}}$ computed from a few control tiles can be small by chance, which makes $d'$ large. For noise in which adjacent pixels are correlated (independent noise blurred with a Gaussian with a standard deviation of 2 pixels of the noise image), this proportion was 0.22 or less in all conditions.

The proportion of single images with $d'$ above 2 in the positive direction was 0.11 or less for both kinds of noise, and if the stimuli are regarded as independent, the probability that at least 6 of 12 exceed 2 by chance (a necessary condition for the median to exceed 2) is about 0.001, so the probability that the median exceeds 2 by chance is at most about 0.001.

\subsection{Human measurements of the Chevreul illusion}
\label{esm:G.3}

When the brightness at each position within a step of a staircase with a step width of 1.45$^\circ$ was measured by matching with a uniform target, the brightness changed monotonically from one end of the step to the other (six observers)~\citep{kusaka1982suppression}. For a staircase with a step width of 1$^\circ$, the threshold for seeing this gradient was raised most by noise of a lower spatial frequency than the threshold for seeing the edges between steps (about 1~c/deg and about 1.9~c/deg; four observers)~\citep{peromaa2004separation}. No data were found in which the spatial distribution of the percept was measured at different step widths. For the Chevreul illusion, the comparison with the human percept is therefore limited to the direction and to the spatial distribution of the change at these step widths (\S2.5.3), which correspond at 32~px/deg to 32 and 46.4~px in 512-px-equivalent pixels (\S2.1.2); because 46.4~px lies between the levels of 32 and 64~px, both levels were examined and a conclusion was drawn only when it was the same at both.

\subsection{Implementation of the DoG-family baselines}
\label{esm:G.4}

In \texttt{multyscale}~\citep{vincent2021history}, the coordinates at which the filters are sampled do not include the origin, which shifts the output by half a pixel; the filters were therefore rebuilt with the origin at the centre of a pixel (the smoothing windows for the local RMS in LODOG and FLODOG were replaced for the same reason). Filtering used reflection padding of one quarter of the image size (128~px) on each side, which was excluded from the normalisation; the 64-px stimuli were enlarged eightfold by nearest-neighbour interpolation before filtering, and the outputs were averaged back over $8 \times 8$ blocks.

\bibliographystyle{unsrtnat}
\bibliography{references}